\documentclass[letterpaper, 11pt, reqno]{amsart}
\usepackage[utf8]{inputenc}
\usepackage[T1]{fontenc}
\usepackage{xspace}
\usepackage{anyfontsize}
\usepackage[english]{babel}
\usepackage{csquotes}
\usepackage[top = 1in, bottom = 1in, left = 1in, right = 1in]{geometry}
\usepackage{etoolbox}
	\makeatletter
		\patchcmd{\@adjustvertspacing}{plus.7\baselineskip}{minus.14\baselineskip}{}{}
		\patchcmd{\subsection}{-.5em}{.25\linespacing}{}{}
	\makeatother
	\AtBeginDocument{
		\raggedbottom
		\predisplaypenalty = 10000
		\allowdisplaybreaks[1]
		\setlength{\emergencystretch}{4em}
	}
\usepackage[bottom, hang, flushmargin]{footmisc}
	\newlength\tindent
	\newcommand\affiliation[2][*]{\begingroup
		\renewcommand\thefootnote{}\footnote{#1 #2}%
		\addtocounter{footnote}{-1}%
		\endgroup}
	\makeatletter
	\patchcmd{\@maketitle}
		{\dimen@34\p@}
		{\dimen@20\p@}
		{}{}
	\makeatother
\usepackage[skip = 6pt plus 1pt minus 1pt, indent = 0pt]{parskip}

\usepackage{amsmath}
\usepackage{amsthm}
\usepackage{amsfonts}
\usepackage{bm}
\usepackage{mathtools}

\usepackage{booktabs}
\usepackage{multirow}
\usepackage{adjustbox}
\usepackage{colortbl}
\usepackage{needspace}
\usepackage{placeins}
\usepackage{graphicx}
\usepackage{subcaption}
\usepackage{caption}
\usepackage{float} 
\usepackage{xcolor}
	\definecolor{forestgreen}{RGB}{34, 139, 34}
	\definecolor{tomato}{RGB}{255, 99, 71}
	\definecolor{royalblue}{RGB}{65, 105, 225}

\definecolor{green}{HTML}{009E73}
\definecolor{blue}{HTML}{0072B2}
\definecolor{light_gray}{HTML}{F4F4F4}
\definecolor{light_blue}{HTML}{EEF2FC}
\definecolor{light_green}{HTML}{EDF6ED}
\newcommand{\tablestyle}{\fontsize{9}{11}\selectfont\renewcommand{\arraystretch}{1.05}\setlength{\tabcolsep}{4pt}}
\newcommand{\bestscore}[1]{\textcolor{green}{\textbf{#1}}}
\newcommand{\bestretention}[1]{\textcolor{blue}{\textbf{#1}}}
\newcommand{\scoreretention}[2]{\shortstack[r]{#1\\[-2pt]{\fontsize{6}{7}\selectfont #2}}}

\usepackage{enumitem}
	
\usepackage{silence}
\usepackage[normalem]{ulem}

\graphicspath{{../figures/}}
\usepackage{amssymb}
\usepackage{array}
\usepackage{tabularx}
\usepackage{paralist}
\renewcommand{\arraystretch}{1.08}
\AtBeginDocument{\frenchspacing}

\usepackage{fontawesome5}

\usepackage[colorlinks = true, linkcolor = gray, citecolor = gray, urlcolor = gray]{hyperref}
\usepackage[backref = true, style = alphabetic, sortcites = true, maxcitenames = 2, maxbibnames = 99, backend = biber, natbib = true, url = false]{biblatex}
	\defbibheading{bibliography}[\refname]{%
		\section*{#1}%
		\markboth{\MakeUppercase{\shortauthors}}{\MakeUppercase{\shorttitle}}%
	}
	\AtBeginRefsection{\GenRefcontextData{sorting = ynt}}
	\AtEveryCite{\localrefcontext[sorting = ynt]}
	\renewbibmacro*{title}{%
		\iffieldundef{title}{}
		{\iffieldundef{url}
			{\printtext[title]{\printfield[titlecase]{title}}}%
			{\printtext[title]{\href{\thefield{url}}{\printfield[titlecase]{title}}}}
		}}
\usepackage{doi}
\usepackage{cleveref}
	\crefname{table}{tab.}{tabs.}
	\Crefname{table}{Tab.}{Tabs.}
	\crefname{figure}{fig.}{figs.}
	\Crefname{figure}{Fig.}{Figs.}
	\crefname{equation}{eq.}{eqs.}
	\Crefname{equation}{Eq.}{Eqs.}
	\crefname{section}{section}{sections}
	\Crefname{section}{Section}{Sections}
	\crefname{appendix}{appendix}{appendices}
	\Crefname{appendix}{Appendix}{Appendices}
	\AddToHook{cmd/appendix/before}{%
		\crefalias{section}{appendix}%
		\crefalias{subsection}{appendix}%
		\crefalias{subsubsection}{appendix}%
	}

\newcommand{\authorname}[1]{\mbox{\MakeUppercase{#1}}}

\AddToHook{cmd/tableofcontents/before}{%

}
\makeatletter
	\def\@tocline#1#2#3#4#5#6#7{\relax
		\ifnum #1 > \c@tocdepth 
		\else
			\par \addpenalty\@secpenalty\addvspace{#2}%
			\begingroup \hyphenpenalty\@M
			\@ifempty{#4}{%
				\@tempdima\csname r@tocindent\number#1\endcsname\relax
			}{%
				\@tempdima#4\relax
			}%
			\parindent\z@ \leftskip#3\relax \advance\leftskip\@tempdima\relax
			\rightskip\@pnumwidth plus4em \parfillskip-\@pnumwidth
			#5\leavevmode\hskip-\@tempdima
				\ifcase #1
				\or\or \hskip 1em \or \hskip 2em \else \hskip 3em \fi%
				\ifnum #1 = 1 {\bfseries #6}\else #6\fi\nobreak\relax
			\dotfill\hbox to\@pnumwidth{\ifnum #1 = 1 \hss{\bfseries #7}\else \@tocpagenum{#7}\fi}\par
			\nobreak
			\endgroup
		\fi}
\makeatother

\makeatletter
\AddToHook{cmd/appendix/after}{%
	
	\setlength{\@fptop}{0pt plus 1fil}
	\setlength{\@fpbot}{0pt plus 1fil}
	\setlength{\@fpsep}{12pt}
	\raggedbottom

}
\makeatother

\newcommand{\norm}[1]{\left\lVert#1\right\rVert}
\newcommand{\abs}[1]{\left\lvert#1\right\rvert}
\newcommand{\real}{\mathbb{R}}

\DeclareRobustCommand{\method}[2][]{\ifmmode\mathtt{#2}#1\else\texttt{#2}#1\xspace\fi}
\NewDocumentCommand{\se}{o}{\IfNoValueTF{#1}{\method{SE}}{\ensuremath{\mathtt{SE}_{\mathtt{#1}}}}}
\newcommand{\ses}{\method[s]{SE}}
\newcommand{\mrl}{\method{MRL}}
\newcommand{\morse}{\method{MORSE}}

\newcommand{\ma}{\method{MA}}
\newcommand{\herl}{\method{HERL}}
\newcommand{\csr}{\method{CSR}}
\newcommand{\csrvtwo}{\method{CSRv2}}
\newcommand{\csrvtwolinear}{\method{CSRv2-linear}}
\newcommand{\sae}{\method{SAE}}
\newcommand{\firstk}{\method{first-k}}
\newcommand{\topk}{\method{top-k}}
\newcommand{\base}{\method{base}}
\newif\ifshowcomment
\showcommenttrue
\NewDocumentCommand{\caporali}{+o +m}{%
\ifshowcomment
	\IfValueT{#1}{\sout{#1} }{\color{tomato}#2}%
\else
	\IfValueT{#1}{#1}%
\fi
}
\NewDocumentCommand{\bismay}{+o +m}{%
\ifshowcomment
	\IfValueT{#1}{\sout{#1} }{\color{royalblue}#2}%
\else
	\IfValueT{#1}{#1}%
\fi
}
\NewDocumentCommand{\sancheti}{+o +m}{%
\ifshowcomment
	\IfValueT{#1}{\sout{#1} }{\color{forestgreen}#2}%
\else
	\IfValueT{#1}{#1}%
\fi
}
\NewDocumentCommand{\sengupta}{+o +m}{%
\ifshowcomment
	\IfValueT{#1}{\sout{#1} }{\color{violet}#2}%
\else
	\IfValueT{#1}{#1}%
\fi
}

\title[Learning and Mixing Sparse Representations of Text Embeddings]{Neither Prefixes nor Expansions: Learning and Mixing Sparse Representations of Text Embeddings}

\author[F. Caporali et al.]{\NoCaseChange{%
	\begin{minipage}{\linewidth}
		\centering
		\authorname{Francesco Caporali}\textsuperscript{*}\\[0.5em]
		Princeton University\\[0.9em]
		\begin{tabular}{@{}c@{\hspace{2em}}c@{\hspace{2em}}c@{}}
			\authorname{Millennium Bismay}    & \authorname{Abhilasha Sancheti} & \authorname{Sailik Sengupta}\\[0.3em]
			\authorname{Danilo Neves Ribeiro} & \authorname{Periklis Petridis} & \authorname{Arshit Gupta}
		\end{tabular}\\[0.5em]
		\faAmazon WS Agentic AI
	\end{minipage}
}}

\date{}
\begin{document}
\begin{abstract}

    Recent work on quantization (e.g., \texttt{TurboQuant} \cite{zandieh2025}) and dimensionality reduction (e.g., Matryoshka Representation Learning \cite{kusupati2022}) demonstrates that text embeddings contain substantial representational redundancy.
    To enforce extreme sparsity (retaining only a small number of active dimensions), prior methods either (1) concentrate information in predetermined leading dimensions (i.e., prefix-based), as in \mrl and Matryoshka-Adaptor, or (2) project embeddings into a higher dimensional space to identify sparse representational axes, as in Contrastive Sparse Representations (\csr) \cite{wen2025} and \csrvtwo \cite{guo2026}.
    We show that neither is necessary.
    We train a lightweight adapter, namely a \emph{Sparsified Expert} (\se), over any base model with a weighted top-$k$ objective to obtain elastic sparse representations within the original embedding dimension.
    Since extreme sparsity favors task-specific performance, we further introduce \emph{Mixture of Representations from Sparsified Experts} (\morse), which combines representations from multiple \ses to recover generality while maintaining sparsity.
    Across three base models, \ses outperform prior methods at ultra-low dimensions, and \morse improves cross-lingual generality over individual \ses and a multilingual \se, revealing a Pareto frontier between representational sparsity and generality.
\end{abstract}

\maketitle
\affiliation[$^{*}$]{Work done during an internship at AWS.
Correspondence to \texttt{fcaporali@princeton.edu}.}

\section{Introduction} \label{sec:introduction}

Modern AI systems increasingly depend on retrieval throughout inference.
In particular, agentic systems repeatedly access external knowledge, memories, skills, and tools through search indexes that grow over time.
While high dimensional representations have demonstrated good performance, the question of whether the representation is compact enough to capture all salient information has been unclear.
Further, larger representations incur increased storage and computational or latency costs at scale.
To address these, existing works have considered reducing the representation dimension \cite{kusupati2022,yoon-etal-2024-matryoshka} or compressing information in a representation via rotations and quantization \cite{ge2014,zandieh2025}.
Interestingly, approaches like Matryoshka Representation Learning (\mrl) \cite{kusupati2022} have demonstrated that performant generalized representations are possible with lower dimensions when learned during training.
Given its popularity, most embedding models today are trained using the \mrl paradigm and therefore support prefix-based compression in the representation space, where the first-$k$ dimensions encapsulate most of the information from a $d$-dimensional base embedding ($d > k$) while retaining reasonable downstream performance.

\begin{figure}[!tbp]
	\centering
	\includegraphics[width = \linewidth]{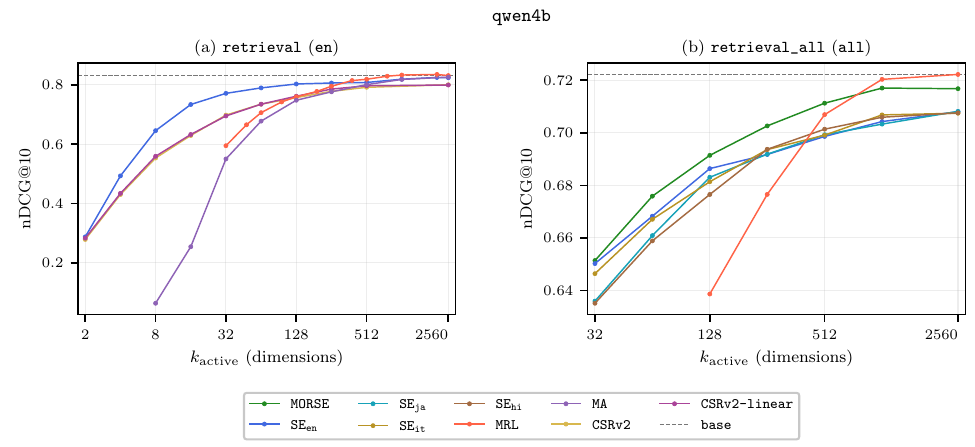}
	\caption{\textbf{Specialization and cross-lingual generality with \texttt{qwen4b}.}
	(a) The English Language Sparsified Expert (\se[en]) achieves the strongest English retrieval performance at ultra-low dimensions from $k \in \{2, 2^2, \ldots, 2^8\}$ against the baselines, \csrvtwo, \csrvtwolinear, Matryoshka Representation Learning (\mrl), Matryoshka-Adaptor (\ma).
	(b) \morse generalizes across languages, English (\texttt{en}), Japanese (\texttt{ja}), Italian (\texttt{it}), and Hindi (\texttt{hi}), leading individual $\se[lang]$ and \mrl on average cross-lingual retrieval tasks for $k \in \{2^5, 2^6, \ldots, 2^9\}$ and approaches the full dimensional \base at full dimension.}
	\label{fig:se-morse-first}
\end{figure}

Recent works have demonstrated that we can compress further using post-hoc adapters~\cite{yoon-etal-2024-matryoshka} or plain truncation \cite{takeshita2026} with a slight impact on downstream performance, but representation quality starts to deteriorate drastically at ultra-low dimensions (see \Cref{fig:se-morse-first}).
To recover from this quality degradation, \csr \cite{wen2025} and \csrvtwo \cite{guo2026} learn ultra-sparse representations that outperform \mrl on specific tasks and datasets, highlighting the trade-off between compression and generality. These two lines of work make different structural choices.
Prefix-based methods (such as \mrl, Matryoshka-Adaptor (\ma), and Hyperbolic Elastic Representation Learning (\herl) \cite{kaushik2026}) fix \emph{which} dimensions are kept, so every input shares the same $k$ dimensions, while \csr and \csrvtwo project embeddings into a higher dimensional space (e.g., $4d$) to identify sparse representational axes.
We ask whether either choice is necessary, or whether a frozen embedding can be reorganized after training into an elastic sparse representation within its original dimension, where each input selects its own active dimensions.

This work makes two contributions.
First, we introduce a \emph{Sparsified Experts} (\ses) training paradigm, showing that neither prefixes nor expansions are necessary.
An \se is a lightweight adapter over a frozen base model that reorganizes its embedding into an elastic sparse representation within the original dimension $d$, where each input selects its own active dimensions and a weighted top-$k$ objective lets one adapter serve every number of active dimensions $k$ from $2$ to $d$ (\Cref{sec:experts}).
As shown in \Cref{fig:se-morse-first}(a), \ses outperform both prefix-based methods (\mrl, \ma) and expansion-based methods (\csrvtwo, \csrvtwolinear) on held-out retrieval at ultra-low dimensions ($k \leq 128$), including on a base model never trained with \mrl (\Cref{sec:model-agnosticity,sec:heavy-compression}).
Second, to improve generality across dimensions and languages, we propose \emph{Mixture of Representations from Sparsified Experts} (\morse), which combines representations from independently trained \ses into one sparse representation (\Cref{sec:mor}).
As shown in \Cref{fig:se-morse-first}(b), \morse leads individual \ses and \mrl on average across languages for $k \in \{2^5, \ldots, 2^9\}$. It outperforms \mrl on every language for $k \leq 256$ and stays within about one point of it at higher dimensions.
It also improves cross-lingual generality over a multilingual \se (\se[multi]) trained on the same data as \morse
(\Cref{sec:morse-cross-lingual,sec:morse_generalizes_better}).
Together, \ses and \morse trace a Pareto frontier between sparsity and generality, indicating which representation to use at which sparsity level i.e., individual \ses at ultra-low dimensions, \morse at moderate dimensions, and \mrl or the base model near full dimension.

\section{Related work} \label{sec:related-work}
Relevant prior works span three adjacent areas: elastic and compressed embeddings, sparse representations, and expert aggregation.

\textit{Elastic and compressed embeddings.}
\mrl trains multiple prefix sizes jointly, concentrating information toward the initial dimensions of an embedding \cite{kusupati2022}.
Each trained prefix can then be used at inference, but this structure must be introduced while training or finetuning the encoder.
While works have shown that embeddings trained without \mrl can also remain competitive under moderate prefix truncation, \mrl becomes more useful under heavy truncation \cite{takeshita2026}. Concurrently, \citet{kaushik2026} propose \herl, a post-hoc adapter trained with a hyperbolic (Lorentzian) contrastive objective that yields dense, nested prefix embeddings and can even expand beyond the base dimension. Like \mrl, \herl retains a shared prefix. 
In contrast, our \ses discard prefixes altogether in favor of input-dependent sparse supports within the base dimension, and \morse consolidates experts to recover generality across languages.
Along another axis, quantization reduces the bits used to encode a vector rather than compressing its dimensions. Optimized product quantization learns a rotation before encoding vector subspaces with codebook identifiers \cite{ge2014}, while \texttt{TurboQuant} uses randomized rotations and scalar quantizers without encoder retraining \cite{zandieh2025}. We note that the quantization methods are complementary to our \ses as each \se learns a lightweight adapter and stores an embedding as a few signed values together with their coordinate indices; quantization can further reduce the bits used to store those values.

\textit{Sparse representations.}
Retrieval with low dimensional embeddings induces sparsity by using vocabulary-indexed coordinates or learning a latent space.
\texttt{SPLADE} learns vocabulary-indexed expansion weights compatible with inverted indexes \cite{formal2021}, while
\csr maps frozen dense embeddings into a nonnegative top-$k$ latent space of dimension $h = 4d$ and trains it with reconstruction and contrastive objectives while inducing sparsity \cite{wen2025}.
Then, \csrvtwo adds target-sparsity annealing and natural task supervision \cite{guo2026}.
A variant of it, namely \csrvtwolinear, trains only the sparse head, while full \csrvtwo also adapts the backbone through \texttt{LoRA}.
All the resulting models are trained separately for benchmark task families at ultra-low sparsity.
\csr and \csrvtwo are the closest representation-level comparisons to our Sparsified Experts (\ses). In contrast to these methods, \ses keep the backbone frozen, use a signed latent space of dimension $d$, and jointly optimize a two-layer sparse autoencoder (\sae) \cite{makhzani2014} across a ladder of active dimensions $k$.
The main experts train only on \texttt{mMARCO} and transfer to \texttt{MMTEB} datasets without being used for adapter training, while a separate diagnostic examines the benchmark-specialized retrieval setting of \csrvtwo (\Cref{app:csrv2}).

\textit{Expert aggregation.}
Embedding expert systems may route inputs among specialized modules or combine their outputs.
\texttt{RouterRetriever} selects a domain-specific \texttt{LoRA} expert for each query \cite{lee2025}, while Mixture of Task Experts (\texttt{MoTE}) routes each task to specialized parameters inside a multitask embedding model \cite{romero2025}.
\morse differs by mapping final representations from independently trained experts into one {\em elastic} sparse representation shared by queries and a single document index. We expand on this in our next section.

\section{Methodology} \label{sec:methodology}
As noted in \Cref{sec:introduction}, existing approaches enable either (task-specific) sparse representations \cite{guo2026} which result in improved downstream performance at low active dimensions or generalized (across tasks) reduced dimension representations \cite{kusupati2022} but not both. We therefore question two common paradigms: restricting compact representations to prefixes learned with the base model (\mrl) or post hoc (\ma and \herl), and increasing the representation dimension to induce sparsity (i.e., \csrvtwo).
Instead, we ask whether the information in a dense representation can be reorganized after the base model has been trained.
To this end, we first present a Sparsified Expert (\se) training paradigm (\Cref{sec:experts}) that transforms the base model's representations into elastic sparse representations\footnote{Here, elastic means that the same trained adapter supports different numbers of active dimensions at inference without retraining.} within the original dimension, which improves performance at low \textit{active}\footnote{Active dimension refers to the number of nonzero values in a sparse representation.} dimensions, where existing approaches show a significant drop in performance ($k < 128$; see \Cref{fig:se-morse-first}). Second, to improve the generalization of our experts across a range of active dimensions and task (i.e., languages in our case), we introduce Mixture of Representations from Sparsified Experts (\morse) that combines independently trained \ses into one sparse representation that recovers generality while keeping the same storage format (\Cref{sec:mor}). In this work, we focus on retrieval and train experts on different languages (instead of tasks).
However, it is crucial to emphasize that the method is generalizable to other definitions of tasks (e.g., MTEB) or modalities (e.g., images).

\begin{figure}[t]
    \centering
    \includegraphics[width = \linewidth]{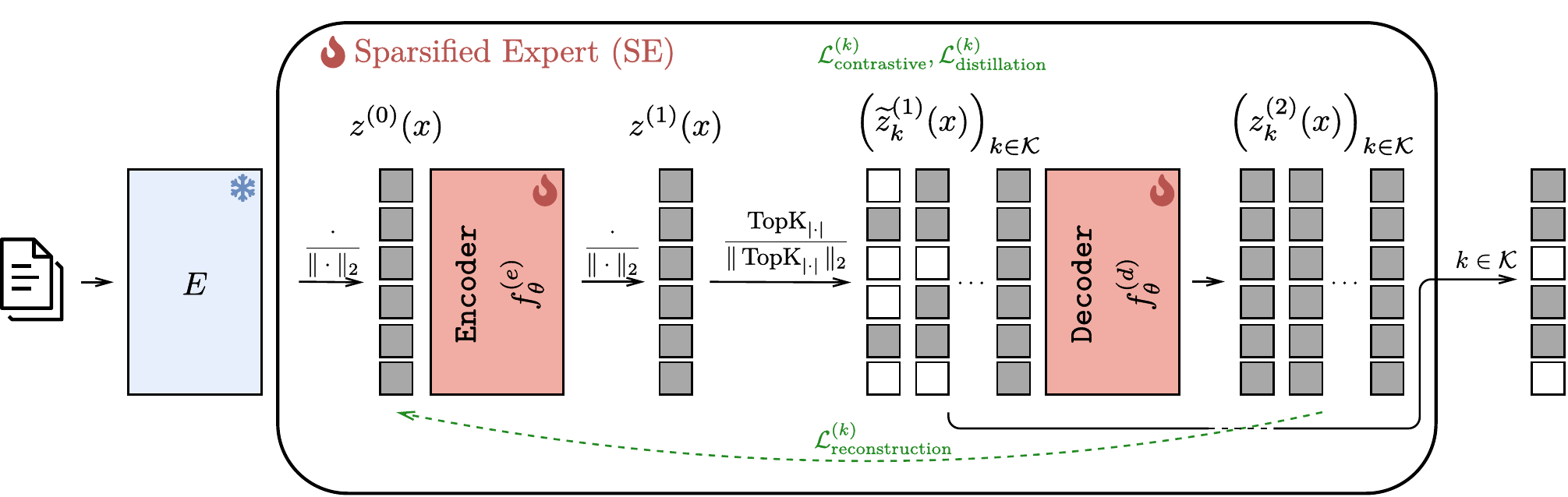}
    \caption{
        Sparsified Expert training and inference.
        A frozen backbone supplies dense query and document representations.
        The trainable encoder and top-$k$ produce signed elastic sparse representations, and a tied decoder reconstructs the backbone representation.
        Inference retains only the encoder and top-$k$.
    }
    \label{fig:expert}
\end{figure}

\subsection{Sparsified Expert Training} \label{sec:experts}

\textit{Architecture.}
Prior work \cite{wen2025} shows that dense representations can be adapted to ultra-sparse representations while retaining reasonable downstream performance.
Inspired by this, we train an \se, which is a lightweight encoder that takes in a normalized version ($z^{(0)}(x) = \frac{z(x)}{\norm{z(x)}_2}$) of the representation $z(x) \in \real^d$ from a frozen base model and transforms it into a $d$-dimensional\footnote{$d$ denotes the full representation dimension of a base model.} elastic sparse representation (see \Cref{fig:expert}).
Unlike \mrl, each input selects its own active dimensions instead of a shared prefix, and unlike \csr and \csrvtwo, the representation keeps the base model's dimension $d$ instead of expanding it.
For the training phase, we also use a decoder tied to the encoder and defined as follows.
\begin{equation*}
    f^{(e)}_\theta(z) = W_2 \operatorname{GELU}(W_1 z), \text{ and } f^{(d)}_\theta(z) = W_1^T \operatorname{GELU}(W_2^T z),
\end{equation*} 
where $W_1, W_2 \in \real^{d \times d}$.
Note that we do not use the decoder at inference time.
\begin{equation} \label{eq:expert-code}
    \begin{aligned}
        & z^{(1)}(x) = f^{(e)}_\theta\left(z^{(0)}(x) - b_{\text{center}}\right) + b_{\text{latent}}, \\
        & \widetilde z^{(1)}_{k, i}(x) = \begin{cases}
            z^{(1)}_i(x), & i \in \mathcal{I}_k(x), \\
            0, & i \notin \mathcal{I}_k(x),
        \end{cases}, \text{ where }
        \mathcal{I}_k(x) = \operatorname*{argtopk}_{i \in \{1, \ldots, d\}} \abs{z^{(1)}_i(x)}, \\
        & z^{(1)}_k(x) = \frac{\widetilde z^{(1)}_k(x)}{\norm{\widetilde z^{(1)}_k(x)}_2}, \
        z^{(2)}_k(x) = f^{(d)}_\theta\left(\widetilde z^{(1)}_k(x)\right) + b_{\text{center}}.
    \end{aligned}
\end{equation}
We denote the output from the encoder as $z^{(1)}(x)$ and its derived representation with top-$k$ active dimensions as $\widetilde z^{(1)}_k, \forall k < d$.
The decoder takes in the unnormalized representation $\widetilde z^{(1)}_k$ to obtain $z^{(2)}_k(x)$, which is used for computing the reconstruction loss (\cref{eq:rec}).
Here, retrieval encodes a query and candidate documents as normalized embeddings, ranks documents by their cosine similarity (the dot product after normalization), and aims to place relevant documents first.
We train each \se using triplets $\mathcal{B} = \{(q_i, d_i^+, d_i^-)\}_{i = 1}^B$ containing a retrieval query, a positive, and a \texttt{BM25} \cite{robertson2009} derived negative document using \cref{eq:expert-objective}.

\textit{Optimization.}
We train each expert with a weighted top-$k$ objective, which is a reconstruction loss regularized with contrastive and distillation penalizations, to obtain the elastic sparse representation:
\begin{equation} \label{eq:expert-objective}
    \mathcal{L}_{\se} = \sum_{k \in \mathcal{K}} w_k \left(\mathcal{L}_{\text{reconstruction}}^{(k)} + \lambda_{\text{contrastive}} \mathcal{L}_{\text{contrastive}}^{(k)} + \lambda_{\text{distillation}} \mathcal{L}_{\text{distillation}}^{(k)}\right)
\end{equation}
Here, $\mathcal{K} = \{2, 2^2, \ldots\}$ contains powers of two up to $d$, and the weights $w_k$ set which numbers of active dimensions training favors.

The \textit{reconstruction loss} aims to preserve the geometry and semantics of the base model's representation in the learned elastic sparse representation.
\begin{equation} \label{eq:rec}
    \mathcal{L}_{\text{reconstruction}}^{(k)} = \frac{1}{3B} \sum_{i = 1}^B \sum_{x \in \{q_i, d_i^+, d_i^-\}} \norm{z^{(2)}_k(x) - z^{(0)}(x)}_2^2
\end{equation}

We define \textit{contrastive loss} as follows. For a batch of $B$ queries, let $(d_1, \ldots, d_{2B}) = (d_1^+, \ldots, d_B^+, d_1^-, \ldots, d_B^-)$ be the candidate documents.
We define the temperature-scaled similarity between a query and a document as
\begin{equation*}
    s_k(q,d) = \frac{z_k^{(1)}(q)^\top z_k^{(1)}(d)}{\tau}, \text{ where $\tau > 0$ is the temperature.}
\end{equation*}
The corresponding query-to-document similarity distribution is $p_{ij}^{(k)} = \operatorname{softmax}_{j}\left(s_k(q_i,d_j)\right)$.
As multiple candidates may correspond to the same source document,
we define the positive {\em set} for query $q_i$ as $\mathcal{P}_i = \left\{j: \operatorname{id}(d_j) = \operatorname{id}(d_i^+)\right\}$.
The multi-positive contrastive loss is
\begin{equation}
    \mathcal{L}_{\mathrm{contrastive}}^{(k)} = -\frac{1}{B} \sum_{i = 1}^{B} \log\left(\sum_{j \in \mathcal{P}_i} p_{ij}^{(k)}\right).
    \label{eq:contrastive-loss}
\end{equation}
Thus, documents sharing the same source as $d_i^+$ are treated as positives rather than false negatives.
When $\mathcal{P}_i = \{i\}$, this objective reduces to the standard InfoNCE loss.

\textit{Distillation loss.} The loss in \cref{eq:dist} aims at ensuring that the query-document similarity distribution obtained using the elastic sparse representation from an expert (student) is similar to that obtained using the representation from the base model (teacher).
The teacher distribution $p_i^{(0)}$ uses normalized backbone embeddings with the same candidate documents and temperature.
\begin{equation} \label{eq:dist}
    \mathcal{L}_{\text{distillation}}^{(k)} = \frac{\tau^2}{B} \sum_{i = 1}^B D_{\text{KL}}\left(p_i^{(0)} \mathrel{\|} p_i^{(k)}\right)
\end{equation}
Since \se training does not rely on prefix dimensions, it also applies to base models not trained with \mrl (\Cref{sec:model-agnosticity}).

\textit{Training Details.}
We train language-specific \ses on 100k triples from the respective language subset of the \texttt{mMARCO} dataset.
We use hard-negatives and ensure each minibatch contains both positive and negative documents for a query.
We observed that the corpus had duplicate documents and treat all of them as positives for a query.
We use the \texttt{Muon} \cite{jordan2024} optimizer for matrix parameters and \texttt{Adam} \cite{kingma2015} for vector parameters.
\Cref{app:objectives,app:implementation} report parameter initialization and count details, and further implementation and weight schedule details, respectively.

\subsection{Mixture of Representations from Sparsified Experts} \label{sec:mor}
An \se improves sparse representations at ultra-low active dimensions for one task (=language), but it may not generalize across the full span of dimensions and across tasks (=languages) (see \Cref{fig:q06b_morse_comparison}).
A system serving several languages would then need one index per expert, or a step that picks an expert for each query.
Instead, \morse combines the representations from independently trained \ses into a single sparse representation that is stored in one index.

\begin{figure}[t]
    \centering
    \includegraphics[width = \linewidth]{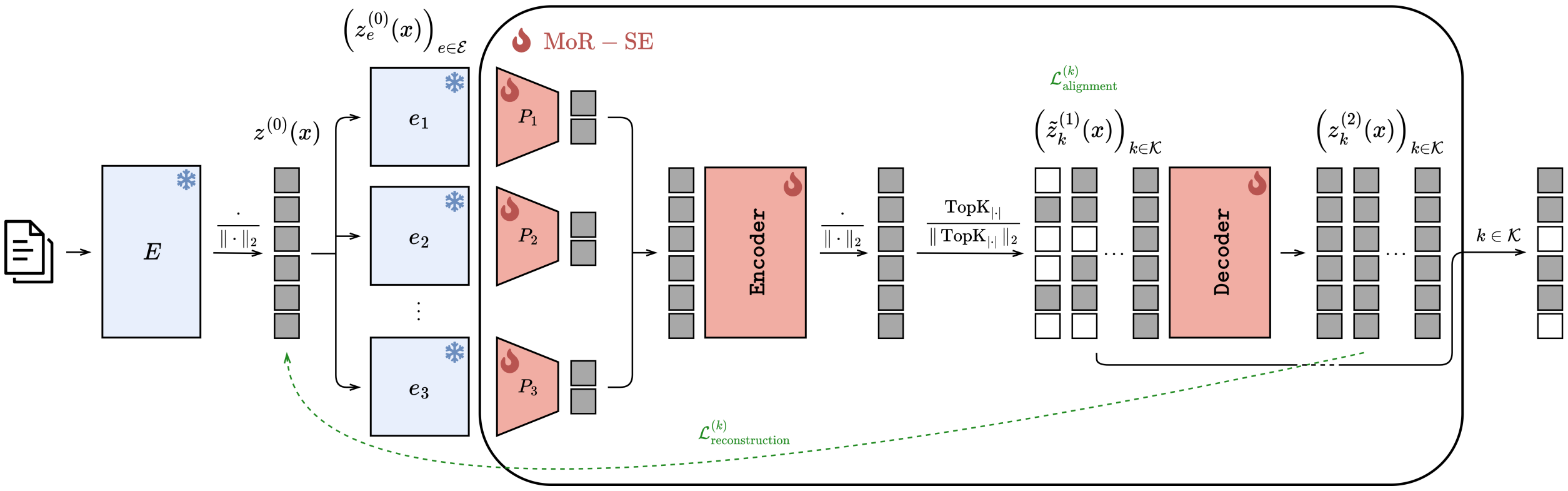}
    \caption{
        \morse:
        Frozen expert representations are independently projected, concatenated, and encoded into one signed latent vector.
        Magnitude top-$k$ produces the stored representation, while a training-only decoder supplies reconstruction supervision.
    }
    \label{fig:mor}
\end{figure}

\textit{Architecture.}
Let $z_{e_j}^{(0)}(x) \in \real^d$ denote the normalized full dimensional representation from expert $e_j$, for $j \in \{1, \ldots, n\}$.
\morse (see \Cref{fig:mor}) first projects each expert's full-dimension representation into a $p = \frac{d}{n}$-dimensional representation using a projection matrix $P_j \in \real^{p \times d}$.
The projected representations are concatenated to obtain a $d$-dimensional representation.
\begin{equation*}
    z^{(1)}(x) = W_{e} \operatorname{concat}_{j = 1}^{n}\left(P_j z_{e_j}^{(0)}(x) + b_j\right) + b_{e}
\end{equation*}
Here $W_{e} \in \real^{d \times np}$.
\morse uses the same absolute top-$k$ operation and normalization as each expert, with a training-only decoder:
\begin{equation*}
    z^{(2)}_k(x) = W_{d} \widetilde z^{(1)}_k(x) + b_{d}
\end{equation*}
Here $W_d \in \real^{d \times d}$.
\morse therefore has the same dimension and storage format as one expert.

\textit{Optimization.}
We train \morse using a combination of reconstruction and alignment objectives with a top-$k$ schedule similar to that used in \se training as defined in \cref{eq:mor}.
\begin{equation} \label{eq:mor}
    \mathcal{L}_{\morse} = \sum_{k \in \mathcal{K}_{\morse}} w_k \left(\mathcal{L}_{\text{reconstruction}}^{(k)} + \lambda_{\text{alignment}} \mathcal{L}_{\text{alignment}}^{(k)}\right).
\end{equation}
The reconstruction loss is defined the same way as in \cref{eq:rec} and serves the same purpose.
For each data triple $i$, we define the frozen expert and \morse margins and the alignment loss as follows:
\begin{equation*}
    \begin{aligned}
        \Delta_{e_j, i} &= z_{e_j}^{(0)}(q_i)^T \left(z_{e_j}^{(0)}(d_i^+) - z_{e_j}^{(0)}(d_i^-)\right),\\
        \Delta_{\morse_k, i} &= z_k^{(1)}(q_i)^T \left(z_k^{(1)}(d_i^+) - z_k^{(1)}(d_i^-)\right),\\
        \mathcal{L}_{\text{alignment}}^{(k)} &= \frac{1}{B} \sum_{i = 1}^B \max\left(0, \max_j \Delta_{e_j, i} - \Delta_{\morse_k, i}\right)
    \end{aligned}
\end{equation*}
where $\Delta_{e_j,i}$ measures how well expert $e_j$ separates the positive document from the negative one for query $q_i$, and $\Delta_{\morse_k,i}$ is the same for \morse.
Thus, at each active dimension $k$, the \textbf{alignment loss} pushes \morse to match its strongest constituent expert on every example, encouraging preservation of the strongest expert's signal.

\textit{Training Details.}
We train \morse on 25k \texttt{mMARCO} triples per language over $n = 4$ frozen language experts, one each for English, Hindi, Japanese, and Italian.
The experts' full-dimension representations ($k = d$) are used throughout training and evaluation.
The concatenation uses the same input sample processed by the four language experts.
Further details on implementation, the weighted top-$k$ schedule, parameter initialization, and parameter counts are provided in \Cref{app:implementation,app:objectives}.

\section{Experimental setup} \label{sec:experimental-setup}
Since \ses can be trained over any base embedding model, regardless of architecture or whether the training process considered \mrl, we consider both decoder-only (\texttt{Qwen3-Embedding-0.6B}, \texttt{qwen0.6b}, and \texttt{Qwen3-Embedding-4B}, \texttt{qwen4b} \cite{zhang2025}) and encoder-only (\texttt{BGE-M3}, \texttt{bge0.6b} \cite{chen2024}) multilingual base models in our experiments (see \Cref{tab:model-info} for parameter and embedding dimension details).
Specifically, each language expert is trained on respective language's data subset of \texttt{mMARCO} \cite{bonifacio2021}, which is a machine-translated multilingual extension of \texttt{MS MARCO} \cite{msmarco}.
We use similar sub-set of queries and documents in
English (\texttt{en}), Japanese (\texttt{ja}), Italian (\texttt{it}), and Hindi (\texttt{hi}) for training the four experts, and refer to them as \se[en], \se[ja], \se[it], and \se[hi], where subscripts identify the training language. In addition, we also train \se[multi] for their pooled multilingual counterpart.

\textit{Baselines.}
We compare \ses and \morse to the following setups: \begin{inparaenum}[(1)]
\item{full dimensional representation from backbone model (\base),}
\item{first-$k$ dimensions from \texttt{Qwen3-Embedding} (\mrl); since \texttt{bge0.6b} is not trained with \mrl, we instead use its first-$k$ dimensions and its $k$ largest-magnitude dimensions (top-$k$)}
\item{first-$k$ dimensions from Matryoshka-Adaptor \cite{yoon-etal-2024-matryoshka} which trains a lightweight adapter over a text embedding model to obtain \mrl-like representations (\ma),}
\item{top-$k$ sparse representation from \csrvtwo \cite{guo2026} and its \texttt{LoRA}-disabled version (\csrvtwolinear),}
\item{a multilingual \se (\se[multi]) trained on $25$k triples per language
same as \morse, and finally}
\item{a simple mean of representations obtained from all the experts (\morse (unweighted)).}
\end{inparaenum}

\textit{Data and Evaluation Metrics.}
We use five primary retrieval datasets per language (\texttt{retrieval}) from \texttt{MMTEB} \cite{enevoldsen2025} to evaluate the \ses, \morse, and the baselines to ensure there is no train-test overlap.
An additional eight English datasets form \texttt{retrieval\_extended} (their union is \texttt{retrieval\_all}).
We also use multi-hop retrieval (\texttt{retrieval\_hard}) and seven English non-retrieval tasks (\texttt{tasks}).
To measure cross-lingual transfer, we evaluate each \se[lang] on the other three languages, keeping queries and documents in the same language.
We mainly report \texttt{nDCG@10}, and report \texttt{Recall@10} in the appendix (\Cref{tab:qwen3-06b-mmteb-retention,tab:qwen3-4b-morse-0002-mmteb-retention,tab:bgem3-mmteb-retention}).

Additionally, we compute a \textbf{retention score} to measure the amount of full dimensional backbone's quality that is preserved after reducing the representation to $k$ dimensions as below:
\begin{equation*}
	\operatorname{retention}_{M, k, \mathcal{D}} = 100\% \times \frac{\sum_{r \in \mathcal{D}} s_{M, k, r}}{\sum_{r \in \mathcal{D}} s_{\text{backbone}, k_{\text{backbone}}, r}}.
\end{equation*}
Here, $\mathcal{D}$ denotes dataset group, $s_{M, k, r}$ refers to the retrieval score of model $M$ at active dimension $k$ on dataset $r$, and $k_{\text{backbone}}$ is the full output dimension of the corresponding backbone.
The evaluation dataset groups are defined in \Cref{app:models-datasets}.

\section{Results} \label{sec:results}
In this section, we first show that \ses work on any base model, including one that is not originally trained with \mrl (\Cref{sec:model-agnosticity}).
These \ses show strong task-specific performance in ultra-sparse compression regimes (\Cref{sec:heavy-compression}).
On task-specific metrics, \morse outperforms \ses beyond a certain number of active dimensions ($k$), and beats other baseline representations (\Cref{sec:morse-cross-lingual}).
On cross-lingual settings, \morse shows better generalization than \ses, even at low dimensions (\Cref{sec:morse_generalizes_better}).
Finally, we evaluate transfer to held-out \texttt{MMTEB} tasks (\Cref{subsec:mmteb-transfer}).

\subsection{Model-Agnostic \ses} \label{sec:model-agnosticity}
\begin{figure}[!htbp]
	\centering
	\includegraphics[width = \linewidth]{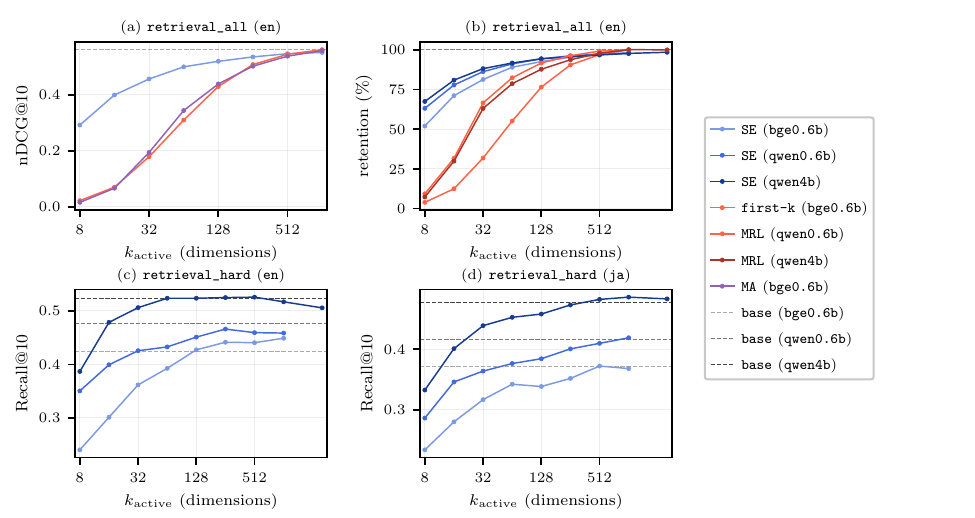}
	\caption{
		Model-agnostic sparsification: (a) \se[en] introduces ultra-sparsity in \texttt{bge0.6b}, (b) \se and \mrl retention across backbones, and (c--d) \se[en] and \se[ja] improve multi-hop retrieval on \texttt{MuSiQue} and \texttt{MuSiQue-ja}, respectively.}
	\label{fig:bgem3-musique}
\end{figure}
To show that \ses work regardless of the base model, we compare them against (1) \mrl when models are natively trained with \mrl, (2) \firstk, which mimics $k_{\mrl}$, for non-\mrl models, such as \texttt{bge0.6b}, and (3) \ma (trained on the same training data of \texttt{mMARCO}).
We could not reproduce \csrvtwo's training, and its released model covers only \texttt{qwen4b}, so we compare against it in \Cref{sec:heavy-compression}.

In \Cref{fig:bgem3-musique}(a), we see our expert \se[en] outperforms both \ma and \firstk on every $k \leq 512$.
As shown in \Cref{fig:bgem3-musique}(b), we also find that \texttt{bge0.6b} \se[en] retention curve follows a similar curve as \texttt{qwen0.6b} and \texttt{qwen4b} \se[en] showing that the method is robust for native and non-native \mrl models, retaining approximately $90\%$ of \base \texttt{bge0.6b} performance at $k = 64$, a similar retention quality to \texttt{qwen0.6b} and \texttt{qwen4b} with their respective base model performances.
In complex multi-hop retrieval datasets, such as \Cref{fig:bgem3-musique}(c--d), $\se[en]^{\mathtt{bge0.6b}}$ exceeds the \texttt{bge0.6b} base model performance and approaches that of $\se[en]^{\mathtt{qwen0.6b}}$, which is an \mrl-native model.
Thus, {\em the weighted top-$k$ generalizes across both native and non-native \mrl models; it helps {\em \texttt{bge0.6b}}, a non-native \mrl model, be at par with native \mrl models in ultra-low dimensions.}

\subsection{Performant \ses in Ultra-sparse Regimes} \label{sec:heavy-compression}
\begin{figure}[!htbp]
	\centering
	\includegraphics[width = \linewidth]{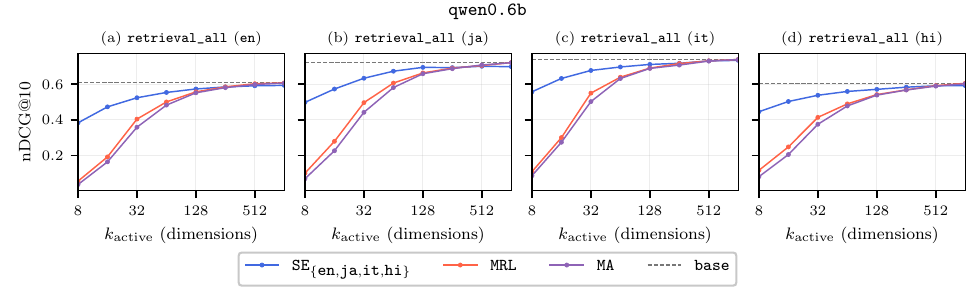}
	\caption{\texttt{qwen0.6b} language experts consistently outperform \mrl and \ma across English, Japanese, Italian, and Hindi retrieval tasks for $k \leq 128$.}
	\label{fig:q06b_experts}
\end{figure}
In \Cref{fig:se-morse-first}(a), we showed that \se[en], our English Sparsified Expert outperforms every baseline for $k \leq 128$. Notably, it outperforms \csrvtwo and \csrvtwolinear \cite{guo2026}, which are specifically designed for ultra-sparse regimes, for $k > 2$.
Since we could not reproduce \csrvtwo's training, we directly score the authors' released retrieval model with its released \texttt{LoRA} for \csrvtwo, and with \texttt{LoRA} disabled for \csrvtwolinear.
Further, we train \ses only on \texttt{mMARCO} and test on \texttt{MMTEB}, whereas \csrvtwo and \csrvtwolinear were also trained on \texttt{MMTEB} datasets, thereby showcasing that our method generalized better compared to these SoTA ultra-sparse methods.
The results also highlight that our language experts \se[en], \se[ja], \se[it], and \se[hi] consistently outperform \texttt{Qwen3} \cite{zhang2025} models that are natively trained with \mrl \texttt{qwen0.6b} (see \Cref{fig:q06b_experts}, and \Cref{fig:q4b_bgem3_experts} for \texttt{qwen4b} and non-MRL trained \texttt{bge0.6b}) for $k_{\mrl} \in \{2^5, 2^6, 2^7\}$. 
We also outperform \ma for $k_{\ma} \in \{2^3, 2^4, 2^5, \ldots, 2^8\}$ on all backbones and languages (full results on individual experts are in \Cref{tab:qwen3-06b-mmteb-retention,tab:qwen3-4b-morse-0002-mmteb-retention,tab:bgem3-mmteb-retention}).
Thus, {\em without a shared prefix or an expanded space, our \ses are SoTA at ultra-low dimensions and beat \mrl for $k \leq 128$.}

\subsection{Task-specific Dominance of \ses and \morse} \label{sec:morse-cross-lingual}
\begin{figure}[!htbp]
	\centering
	\includegraphics[width = \linewidth]{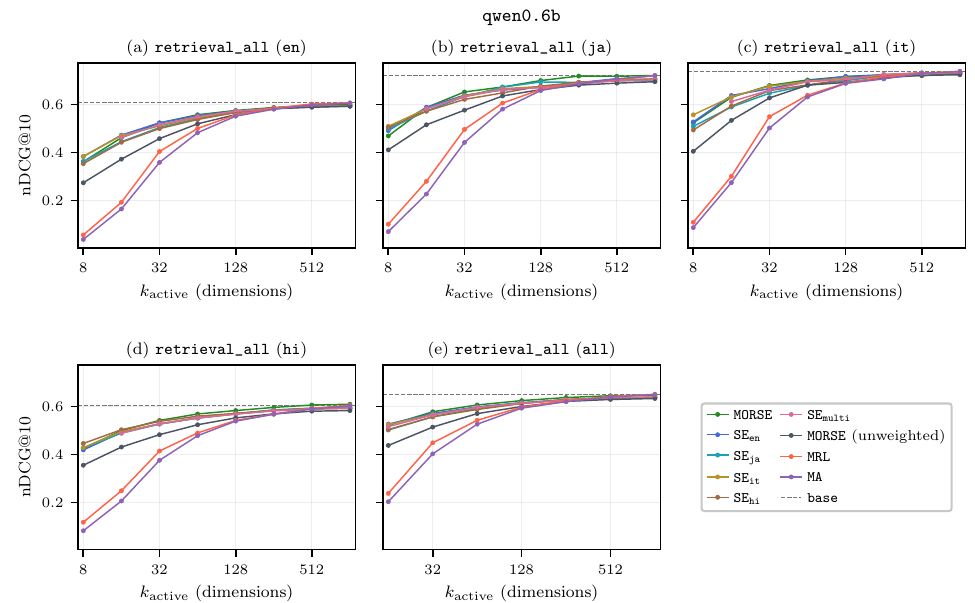}
	\caption{(a)--(d) Language \ses outperform \morse at $k = 8$, and \morse outperforms \mrl for $k \leq 256$. (e) \morse generalizes across different languages and outperforms every language \se and \mrl at $k \in \{2^5, 2^6, \ldots, 2^9\}$.
	Panels use \texttt{retrieval\_all}, with (e) averaging all 28 dataset-language evaluations.}
	\label{fig:q06b_morse_comparison}
\end{figure}
\se outperforms all baselines for $k \leq 128$, after which \mrl (i.e., a generalized embedding model) outperformed experts.
We developed \morse to overcome this performance gap. Precisely, \morse was trained with a focus on $k \geq 16$, as described in \Cref{par:morse_implementation} to generalize performance beyond extremely small $k$ dimensions, and improve the overall task performance. For baseline comparison, we also trained \se[multi], a Sparsified Expert with multiple languages, and \morse (unweighted), a vanilla averaging across language-specific \ses.
We observe in \Cref{fig:q06b_morse_comparison} that for \texttt{qwen0.6b}, the language-specific \se outperforms \morse at $k = 8$, \morse outperforms \ma for $k \leq 256$, and \morse is similar to \mrl and the \base model's performance for all languages but English.
We see similar trends for \texttt{qwen4b} and \texttt{bge0.6b} as shown in \Cref{fig:q4b_bgem3_experts}.
Thus, {\em \ses and \morse offer complementary strengths along the compression axis: \ses provide the strongest retrieval at the lowest dimensions, while \morse improves over individual experts at moderate dimensions and approaches the respective base models at full dimension.}

\subsection{\morse's Task-generalization across Representation Dimensions} \label{sec:morse_generalizes_better}
\begin{figure}[!htpb]
	\centering
	\includegraphics[width = \linewidth]{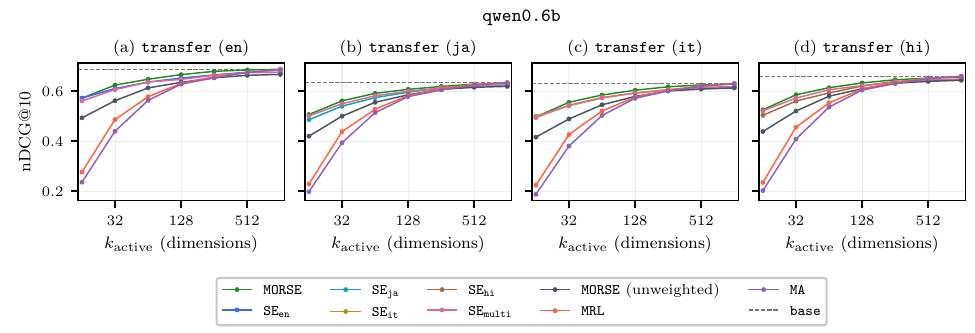}
	\caption{Cross-lingual generalization of \texttt{qwen0.6b}: panels (a)--(d) evaluate each $\se[lang]$ on retrieval tasks from the other three languages against \morse, \morse (unweighted), \se[multi], \mrl, \ma, and \base.
	}
	\label{fig:q06b_leave_one_out}
\end{figure}
In \Cref{sec:morse-cross-lingual}, we saw that language \ses outperformed \morse at ultra-low dimensions for same-language retrieval tasks.
When transferring across languages, \morse generally improves over \ses at low dimensions, with the exact crossover point depending on the backbone and expert. However, the \morse (unweighted) leads to poorer results than language \ses, showing that vanilla averaging is not generalizable. Similar to \morse, \Cref{fig:q4b_bgem3_leave_one_out,fig:q06b_leave_one_out} show that \se[multi] actually performs on par or better than language \ses, showing multilingual training translates to better generalization. We note that while the trends are similar and \morse leads by a narrow margin, we expect \morse, which can leverage its slightly higher number of parameters with more flexibility at the introduction of a new task, to edge out \se[multi] with a higher margin when task definitions are more disparate to limit notions of transferability (that existing between languages in our current setup).
In summary, \morse continues to lead the performance consistently for $k \leq 512$, and performs similar to \mrl and approaches base model's performance at full dimensions.
Thus, {\em our method combines task-specific \ses into a task-agnostic \morse representation that generally improves transfer at low active dimensions and approaches the base at full width.}
We delved into this interesting behavior of sparse representations in details in \Cref{sec:expert-morse-heatmap}, and highlight that \mrl loses complete structural integrity compared to base model at ultra-sparse dimensions (leading to checkerboard and stripe patterns), while \morse and \ses maintain closer alignment with additional degrees of freedom. However, at higher $k = 1024$, native \mrl (counterintuitive to its value-proposition) overtakes \morse in both base structure alignment and neighbor recall.

\subsection{\texttt{MMTEB} Task Transfer} \label{subsec:mmteb-transfer}

While \morse was general across cross-lingual retrieval tasks, we also measured generalization on out-of-domain tasks in \texttt{MMTEB}.
On eight held-out retrieval tasks (\texttt{retrieval\_extended} panels), we observed that \se[en] holds its performance compared to \mrl, while \csrvtwo and \csrvtwolinear outperforms \se[en] at low dimensional representations, $k < 64$ (see \Cref{fig:expert-transfer-metric}).
We believe this is owing to \csrvtwo and \csrvtwolinear's training on the exact same datasets, while \se[en] has only been trained entirely on \texttt{mMARCO}.
On seven non-retrieval tasks, \se[en] performs at par with \mrl for $k \leq 128$ and with \csrvtwo and \csrvtwolinear  on the 7 non-retrieval tasks across all dimensions.
Thus, {\em our methods generalize beyond the language dimension and well across other task dimensions}.

\Cref{tab:task-detail} also reports \morse on these seven tasks: its mean exceeds the English \se in 11 of 12 backbone--k comparisons.

\section{Discussion} \label{sec:discussion}

\textit{Relationship between Storage and active dimension $k$.}
We explain the difference between amount of storage required for \mrl-based $k$-dimensional representation and sparse representations obtained in this work or prior works \cite{wen2025,guo2026}.
For any $k < d$, \se and \morse each store one \texttt{fp32} value and one \texttt{uint16} index per active dimension.
At $k = d$, every dimension's value is stored without the need to store index.
\begin{equation*}
	\operatorname{storage}_{\text{sparse}}(k) = \begin{cases}
		6k \text{ bytes}, & k < d, \\
		4k \text{ bytes}, & k = d,
	\end{cases}
	\text{ and } \operatorname{storage}_{\mrl}(k) = 4k \text{ bytes}.
\end{equation*}
Thus, for $k < d$, \se and \morse each use $1.5$ times as much storage as a dense \mrl prefix at the same $k$.
While we report metric scores for the same $k$ across models in the main paper, we also show that \morse is on par or outperforms the baselines even at (approximate) same storage (see \Cref{fig:matched_storage_fig_1}).

\textit{Efficiency.}
Each text requires one backbone pass, followed by an expert adapter and top-$k$ selection.
At $d = 1024$, an expert head uses $2.10M$ parameters ($0.4\%$ of the backbone).
\morse evaluates the four frozen expert heads after the shared backbone pass, then applies an aggregation head with $3.15M$ parameters during training and $2.10M$ at inference.
This makes encoding more expensive than using one expert, but does not multiply the persistent retrieval cost i.e., each document contributes one $6k$-byte representation for $k < d$ (or $4d$ bytes at the full dimension) to one shared index.
Sparse matrix or inverted-index scoring can then operate directly on the $k$ stored dimensions.

\textit{Limitations.}
The current objective assigns fixed weights to the supported dimensions, creating optimization imbalances across different $k$ values and tying the resulting trade-off to a manually chosen schedule.
A next step would include learning these weights jointly with the representation, subject to constraints or regularization that prevent the objective from collapsing onto one active dimension.
More broadly, our experiments apply this training paradigm only through post-hoc adapters.
Its competitiveness in that setting motivates full-backbone training as an alternative to \mrl.
If implemented effectively, end-to-end training could move the current quality-storage Pareto frontier and expose new Pareto-optimal compression points, but this remains to be established experimentally.

\section{Conclusion} \label{sec:conclusion}
We introduced a model-agnostic lightweight post-hoc adapter called Sparsified Expert (\se), that uses a weighted top-$k$ objective to create an elastic sparse representation that retains performance similarly for native and non-native \mrl base models.
\ses create a sparse dimensional representations while maintaining structure better than \mrl as compared to respective base models.
We further introduce \morse, which consolidates independently trained experts into an elastic sparse representation improving on cross-lingual generality and performing close to base model at full dimensions.
Individual experts remain stronger in some ultra-sparse settings.
Together, \se and \morse trace a Pareto frontier across the elastic representations, establishing sparse expert adaptation and representation-level aggregation as practical alternatives to prefix-based compression.

\section*{AI use statement}
Generative AI tools assisted with manuscript organization and editing, literature and result checks, LaTeX and plotting code, interpretation of experimental results, and refinement of the machine-translated Japanese \texttt{MuSiQue} data.
The authors reviewed all AI-assisted work and take responsibility for the final text, claims, code, data, and artifacts.

\section*{Reproducibility statement}
The main text specifies the architecture, objectives, training data, evaluation protocol, metrics, and storage accounting.
\Cref{app:models-datasets,app:objectives,app:implementation,app:csrv2,app:detailed-results} provide model and dataset inventories, initialization and parameter counts, training and selection details, exact external artifact identities, and supporting results.
Release of code and model artifacts is pending legal approval.

\clearpage
{\sloppy\printbibliography}

@misc{bonifacio2021,
	title = {{mMARCO: A Multilingual Version of the MS MARCO Passage Ranking Dataset}},
	author = {Luiz Bonifacio and Vitor Jeronymo and Hugo Queiroz Abonizio and Israel Campiotti and Marzieh Fadaee and Roberto Lotufo and Rodrigo Nogueira},
	year = {2021},
	note = {arXiv preprint 2021},
	url = {https://doi.org/10.48550/arXiv.2108.13897}
}

@inproceedings{kaushik2026,
  title     = {Elastic Representations via Hyperbolic Geometry},
  author    = {Kaushik, Arjun Ramesh and Chakraborty, Rudrasis and Ratha, Nalini and Govindaraju, Venu},
  booktitle = {Advances in Neural Information Processing Systems (NeurIPS)},
  year      = {2026},
  note      = {arXiv:2611.11001}
}

@misc{bussmann2025,
	title = {{Learning Multi-Level Features with Matryoshka Sparse Autoencoders}},
	author = {Bart Bussmann and Noa Nabeshima and Adam Karvonen and Neel Nanda},
	year = {2025},
	note = {arXiv preprint 2025},
	url = {https://doi.org/10.48550/arXiv.2503.17547}
}

@misc{msmarco,
	title = {MS MARCO: A Human Generated MAchine Reading COmprehension Dataset},
	author = {Payal Bajaj and Daniel Campos and Nick Craswell and Li Deng and Jianfeng Gao and Xiaodong Liu and Rangan Majumder and Andrew McNamara and Bhaskar Mitra and Tri Nguyen and Mir Rosenberg and Xia Song and Alina Stoica and Saurabh Tiwary and Tong Wang},
	year = {2018},
	eprint = {1611.09268},
	archivePrefix = {arXiv},
	primaryClass = {cs.CL},
	url = {https://arxiv.org/abs/1611.09268}
}

@misc{chen2024,
	title = {{M3-Em\-bedding: Multi-Linguality, Multi-Functionality, Multi-Granularity Text Embeddings Through Self-Knowledge Distillation}},
	author = {Jianlv Chen and Shitao Xiao and Peitian Zhang and Kun Luo and Defu Lian and Zheng Liu},
	year = {2024},
	note = {arXiv preprint 2024},
	url = {https://doi.org/10.48550/arXiv.2402.03216}
}

@misc{enevoldsen2025,
	title = {{MMTEB: Massive Multilingual Text Embedding Benchmark}},
	author = {Kenneth Enevoldsen and Isaac Chung and Imene Kerboua and M{\'{a}}rton Kardos and Ashwin Mathur and David Stap and others},
	year = {2025},
	note = {ICLR 2025},
	url = {https://doi.org/10.48550/arXiv.2502.13595}
}

@misc{formal2021,
	title = {{SPLADE: Sparse Lexical and Expansion Model for First Stage Ranking}},
	author = {Thibault Formal and Benjamin Piwowarski and St{\'{e}}phane Clinchant},
	year = {2021},
	note = {SIGIR 2021},
	url = {https://doi.org/10.48550/arXiv.2107.05720}
}

@inproceedings{yoon-etal-2024-matryoshka,
	title = {Matryoshka-Adaptor: Unsupervised and Supervised Tuning for Smaller Embedding Dimensions},
	author = {Yoon, Jinsung and Sinha, Rajarishi and Arik, Sercan O and Pfister, Tomas},
	year = {2024},
	editor = {Al-Onaizan, Yaser and Bansal, Mohit and Chen, Yun-Nung},
	booktitle = {Proceedings of the 2024 Conference on Empirical Methods in Natural Language Processing},
	month = nov,
	address = {Miami, Florida, USA},
	publisher = {Association for Computational Linguistics},
	url = {https://aclanthology.org/2024.emnlp-main.576/},
	doi = {10.18653/v1/2024.emnlp-main.576},
	pages = {10318--10336}
}

@misc{ge2014,
	title = {{Optimized Product Quantization}},
	author = {Tiezheng Ge and Kaiming He and Qifa Ke and Jian Sun},
	year = {2014},
	note = {IEEE Transactions on Pattern Analysis and Machine Intelligence, 36(4):744--755},
	url = {https://doi.org/10.1109/TPAMI.2013.240}
}

@misc{guo2026,
	title = {{CSRv2: Unlocking Ultra-Sparse Embeddings}},
	author = {Lixuan Guo and Yifei Wang and Tiansheng Wen and Yifan Wang and Aosong Feng and Bo Chen and Stefanie Jegelka and Chenyu You},
	year = {2026},
	note = {ICLR 2026},
	url = {https://doi.org/10.48550/arXiv.2602.05735}
}

@misc{huang2024,
	title = {{LoraHub: Efficient Cross-Task Generalization via Dynamic LoRA Composition}},
	author = {Chengsong Huang and Qian Liu and Bill Yuchen Lin and Tianyu Pang and Chao Du and Min Lin},
	year = {2024},
	note = {COLM 2024},
	url = {https://doi.org/10.48550/arXiv.2307.13269}
}

@misc{huerga2025,
	title = {{Optimization of embeddings storage for RAG systems using quantization and dimensionality reduction techniques}},
	author = {Naam{\'{a}}n Huerga-P{\'{e}}rez and Rub{\'{e}}n {\'{A}}lvarez and Rub{\'{e}}n Ferrero-Guill{\'{e}}n and Alberto Mart{\'{i}}nez-Guti{\'{e}}rrez and Javier D{\'{i}}ez-Gonz{\'{a}}lez},
	year = {2025},
	note = {arXiv preprint 2025},
	url = {https://doi.org/10.48550/arXiv.2505.00105}
}

@misc{jordan2024,
	title = {{Muon: An Optimizer for Hidden Layers in Neural Networks}},
	author = {Keller Jordan},
	year = {2024},
	note = {Author's technical report, December 8},
	url = {https://kellerjordan.github.io/posts/muon/}
}

@misc{kachuee2026,
	title = {{Geometry-Preserving Aggregation for Mixture-of-Experts Embedding Models}},
	author = {Sajjad Kachuee and Mohammad Sharifkhani},
	year = {2026},
	note = {arXiv preprint 2026},
	url = {https://doi.org/10.48550/arXiv.2602.14039}
}

@misc{kasela2024,
	title = {{DESIRE-ME: Domain-Enhanced Supervised Information REtrieval using Mixture-of-Experts}},
	author = {Pranav Kasela and Gabriella Pasi and Raffaele Perego and Nicola Tonellotto},
	year = {2024},
	note = {ECIR 2024},
	url = {https://doi.org/10.48550/arXiv.2403.13468}
}

@misc{kingma2015,
	title = {{Adam: A Method for Stochastic Optimization}},
	author = {Diederik P. Kingma and Jimmy Ba},
	year = {2015},
	note = {ICLR 2015},
	url = {https://doi.org/10.48550/arXiv.1412.6980}
}

@misc{kusupati2022,
	title = {{Matryoshka Representation Learning}},
	author = {Aditya Kusupati and Gantavya Bhatt and Aniket Rege and Matthew Wallingford and Aditya Sinha and Vivek Ramanujan and others},
	year = {2022},
	note = {NeurIPS 2022},
	url = {https://doi.org/10.48550/arXiv.2205.13147}
}

@misc{lee2025,
	title = {{RouterRetriever: Routing over a Mixture of Expert Embedding Models}},
	author = {Hyunji Lee and Luca Soldaini and Arman Cohan and Minjoon Seo and Kyle Lo},
	year = {2025},
	note = {AAAI 2025},
	url = {https://doi.org/10.48550/arXiv.2409.02685}
}

@misc{makhzani2014,
	title = {{k-Sparse Autoencoders}},
	author = {Alireza Makhzani and Brendan Frey},
	year = {2014},
	note = {ICLR 2014},
	url = {https://doi.org/10.48550/arXiv.1312.5663}
}

@misc{muqeeth2024,
	title = {{Learning to Route Among Specialized Experts for Zero-Shot Generalization}},
	author = {Mohammed Muqeeth and Haokun Liu and Yufan Liu and Colin Raffel},
	year = {2024},
	note = {ICML 2024},
	url = {https://doi.org/10.48550/arXiv.2402.05859}
}

@misc{nussbaum2025,
	title = {{Training Sparse Mixture Of Experts Text Embedding Models}},
	author = {Zach Nussbaum and Brandon Duderstadt},
	year = {2025},
	note = {arXiv preprint 2025},
	url = {https://doi.org/10.48550/arXiv.2502.07972}
}

@misc{huy2026,
	title = {{MIPIC: Matryoshka Representation Learning via Self-Distilled Intra-Relational and Progressive Information Chaining}},
	author = {Phung Gia Huy and Hai An Vu and Minh-Phuc Truong and Thang Duc Tran and Linh Ngo Van and Thanh Hong Nguyen and Trung Le},
	year = {2026},
	note = {arXiv preprint 2026},
	url = {https://doi.org/10.48550/arXiv.2604.24374}
}

@misc{robertson2009,
	title = {{The Probabilistic Relevance Framework: BM25 and Beyond}},
	author = {Stephen Robertson and Hugo Zaragoza},
	year = {2009},
	note = {Foundations and Trends in Information Retrieval},
	url = {https://doi.org/10.1561/1500000019}
}

@misc{romero2025,
	title = {{Beyond instruction-conditioning, MoTE: Mixture of Task Experts for Multi-task Embedding Models}},
	author = {Miguel Romero and Shuoyang Ding and Corey D. Barret and Georgiana Dinu and George Karypis},
	year = {2025},
	note = {arXiv preprint 2025},
	url = {https://doi.org/10.48550/arXiv.2506.17781}
}

@misc{sokli2024,
	title = {{Investigating Mixture of Experts in Dense Retrieval}},
	author = {Effrosyni Sokli and Pranav Kasela and Georgios Peikos and Gabriella Pasi},
	year = {2024},
	note = {arXiv preprint 2024},
	url = {https://doi.org/10.48550/arXiv.2412.11864}
}

@misc{takeshita2026,
	title = {{To MRL or not to MRL: Text Embeddings are Robust to Truncation Without Matryoshka Learning, Except In Heavy Truncation Scenarios}},
	author = {Sotaro Takeshita and Yurina Takeshita and Simone Paolo Ponzetto and Daniel Ruffinelli},
	year = {2026},
	note = {arXiv preprint 2026},
	url = {https://doi.org/10.48550/arXiv.2605.16608}
}

@misc{tsukagoshi2025,
	title = {{Redundancy, Isotropy, and Intrinsic Dimensionality of Prompt-based Text Embeddings}},
	author = {Hayato Tsukagoshi and Ryohei Sasano},
	year = {2025},
	note = {arXiv preprint 2025},
	url = {https://doi.org/10.48550/arXiv.2506.01435}
}

@misc{wen2025,
	title = {{Beyond Matryoshka: Revisiting Sparse Coding for Adaptive Representation}},
	author = {Tiansheng Wen and Yifei Wang and Zequn Zeng and Zhong Peng and Yudi Su and Xinyang Liu and Bo Chen and Hongwei Liu and Stefanie Jegelka and Chenyu You},
	year = {2025},
	note = {ICML 2025},
	url = {https://doi.org/10.48550/arXiv.2503.01776}
}

@misc{zandieh2025,
	title = {{TurboQuant: Online Vector Quantization with Near-optimal Distortion Rate}},
	author = {Amir Zandieh and Majid Daliri and Majid Hadian and Vahab Mirrokni},
	year = {2025},
	note = {arXiv preprint 2025},
	url = {https://doi.org/10.48550/arXiv.2504.19874}
}

@misc{zhang2025,
	title = {{Qwen3 Embedding: Advancing Text Embedding and Reranking Through Foundation Models}},
	author = {Yanzhao Zhang and Mingxin Li and Dingkun Long and Xin Zhang and Huan Lin and Baosong Yang and others},
	year = {2025},
	note = {arXiv preprint 2025},
	url = {https://doi.org/10.48550/arXiv.2506.05176}
}
\clearpage

\hypersetup{colorlinks = true, linkcolor = black}
\begingroup
\setlength{\parskip}{0pt}
\raggedbottom
\markboth{\MakeUppercase{\shortauthors}}{\MakeUppercase{\shorttitle}}
\clearpage
\endgroup
\hypersetup{colorlinks = true, linkcolor = gray}

\appendix

\setcounter{table}{0}
\setcounter{figure}{0}
\section{Models and datasets} \label{app:models-datasets}

\begin{table}[!hbp]
	\caption{Main evaluation inventory.
	Evaluation groups \texttt{retrieval}, \texttt{retrieval\_\allowbreak{}extended}, \texttt{retrieval\_\allowbreak{}hard}, and \texttt{tasks} denote primary, extended, multi-hop, and non-retrieval evaluation, respectively.
	Primary retrieval uses five datasets per language, and extended retrieval uses eight English datasets.
	Their union is \texttt{retrieval\_\allowbreak{}all}, with 28 dataset-language evaluations.
	Default subsets are used unless a language or version is specified.}
	\label{tab:a2}
	\centering\tablestyle
	\begin{tabularx}{\linewidth}{@{}l l >{\raggedright\arraybackslash}X@{}}
		\toprule
		evaluation & language & datasets \\
		\midrule
		\texttt{retrieval} & \texttt{en}, \texttt{ja}, \texttt{it} & \texttt{BelebeleRetrieval}, \texttt{MultilingualNanoNQRetrieval}, \texttt{MultilingualNanoHotpotQARetrieval}, \texttt{MultilingualNanoFEVERRetrieval}, \texttt{MultilingualNanoDBPediaRetrieval}, using each language's monolingual subset. \\
		\texttt{retrieval} & \texttt{hi} & \texttt{BelebeleRetrieval}, \texttt{MLQARetrieval}, \texttt{MintakaRetrieval}, \texttt{XPQARetrieval}, \texttt{IndicQARetrieval}, using the Hindi monolingual subsets. \\
		\texttt{retrieval\_extended} & \texttt{en} & \texttt{FiQA2018}, \texttt{NFCorpus}, \texttt{SciFact}, \texttt{ArguAna}, \texttt{ClimateFEVERHardNegatives}, \texttt{CQADupstackGamingRetrieval}, \texttt{CQADupstackUnixRetrieval}, \texttt{SCIDOCS}. \\
		\texttt{retrieval\_all} & \texttt{en}, \texttt{ja}, \texttt{it}, \texttt{hi} & Union of the primary and extended groups above. \\
		\texttt{retrieval\_hard} & \texttt{en}, \texttt{ja} & \texttt{MuSiQue} and \texttt{MuSiQue-ja}, respectively. \\
		\texttt{tasks} & \texttt{en} & \texttt{BibleNLPBitextMining} (\texttt{eng\_Latn-aai\_Latn}, bitext mining), \texttt{EmotionClassification.v2} (classification), \texttt{ArXivHierarchicalClusteringP2P} (clustering), \texttt{RTE3} (\texttt{en}, pair classification), \texttt{CorebC2TReranking} (reranking), \texttt{BIOSSES} (semantic textual similarity), \texttt{SummEvalSummarization.v2} (summarization). \\
		\bottomrule
	\end{tabularx}
\end{table}

\begin{table}[!hbp]
	\caption{Evaluated backbones and their native compression support.
	All backbones emit normalized \texttt{fp32} embeddings.
	Full model names and short names are defined in \Cref{sec:experimental-setup}.}
	\label{tab:model-info}
	\centering\tablestyle
	\begin{tabular}{@{}llrrl@{}}
		\toprule
		backbone & architecture & parameters & $d$ & compression \\
		\midrule
		\href{https://huggingface.co/BAAI/bge-m3}{\texttt{bge0.6b}} & encoder-only & 568M & 1024 & none \\
		\href{https://huggingface.co/Qwen/Qwen3-Embedding-0.6B}{\texttt{qwen0.6b}} & decoder-only & 0.6B & 1024 & \mrl \\
		\href{https://huggingface.co/Qwen/Qwen3-Embedding-4B}{\texttt{qwen4b}} & decoder-only & 4B & 2560 & \mrl \\
		\bottomrule
	\end{tabular}
\end{table}

\begin{table}[!hbp]
	\caption{Adapters represented in the reported results.
	Language subscripts follow \Cref{sec:experimental-setup}.
	The \texttt{MTEB}-trained diagnostic is described in \Cref{app:implementation,app:csrv2}.}
	\label{tab:a1}
	\centering\tablestyle
	\begin{tabular}{@{}ll@{}}
		\toprule
		backbone & adapters \\
		\midrule
		\texttt{bge0.6b} & \se[en], \se[ja], \se[it], \se[hi], \se[multi], \morse. \\
		\texttt{qwen0.6b} & \se[en], \se[ja], \se[it], \se[hi], \se[multi], \morse. \\
		\texttt{qwen4b} & \se[en], \se[ja], \se[it], \se[hi], \se[multi], \morse, \texttt{MTEB}-trained \se[en]. \\
		\bottomrule
	\end{tabular}
\end{table}

\textit{Evaluation conventions.}
For \texttt{bge0.6b}, \firstk takes a fixed prefix, while \topk retains the largest-magnitude coordinates.
The \csrvtwolinear comparator disables \texttt{LoRA} in the released \csrvtwo artifact.
In \texttt{transfer} panels, the language code identifies the expert whose training language is excluded from evaluation.
All methods are evaluated on the same remaining languages in \texttt{retrieval\_all}.
Queries and documents remain in the same language.

\FloatBarrier
\setcounter{table}{0}
\setcounter{figure}{0}
\section{Architecture details} \label{app:objectives}

\textit{Expert initialization and size.}
Both encoder matrices are initialized orthogonally, while $b_{\text{center}}$ and $b_{\text{latent}}$ are initialized at zero.
The expert uses $2(d^2 + d)$ parameters during both training and inference because the tied decoder introduces no additional parameters.
This is $2.10$ million at $d = 1024$ and $13.11$ million at $d = 2560$.
Only the encoder and top-$k$ selection are required at inference.

\textit{\morse initialization and size.}
The projections $P_j$ are initialized orthogonally.
In the reported setting, $W_e$ and $W_d$ are initialized as identity matrices, and all biases are initialized at zero.
The aggregation head uses $8pd + 4p + d$ parameters at inference and $d^2 + 8pd + 4p + 2d$ during training.
For $d = 1024$ and $p = 256$, these counts are $2.10$ million at inference and $3.15$ million during training, in addition to the four frozen expert heads.

\textit{Relation to sparse coding.}
\csr and \csrvtwo motivate sparse post-hoc specialization, but the reported main experts keep the backbone frozen and learn a signed latent space of dimension $d$, without increasing the representation dimension.
A single weighted top-$k$ objective supports several storage budgets.
The second stage consolidates compatible experts into one stored sparse representation, rather than selecting a separate document index at query time.
These distinctions concern the representation, supervision, and deployment setting, rather than sparse coding alone.

\textit{Prefix sizes.}
\texttt{Qwen3-Embedding} supports prefix sizes from $32$ to the full dimension, so intermediate sizes such as \texttt{mrl\_48}, \texttt{mrl\_96}, and \texttt{mrl\_192} are valid prefix evaluations.
The discrete prefix sizes used in training are not listed in the technical report \cite{zhang2025}.

\textit{Additional context.}
For prompt-conditioned embeddings, robustness to dimensionality reduction varies by task and correlates with isotropy and intrinsic dimensionality \cite{tsukagoshi2025}.
Training-time extensions such as \texttt{MIPIC} strengthen low dimensional prefixes through relational self-distillation and progressive information chaining \cite{huy2026}.
A post-training comparison evaluates quantization and dimensionality reduction through explicit storage-quality trade-offs \cite{huerga2025}.
Separate work on internal model activations, rather than final embeddings, trains \texttt{Matryoshka SAEs} with nested dictionary prefixes to retain interpretable features at multiple levels of abstraction \cite{bussmann2025}.
\texttt{DESIRE-ME} combines query-side domain specialists after a dense encoder \cite{kasela2024}, while \texttt{SB-MoE} applies one trainable MoE block to final query and document embeddings \cite{sokli2024}.
\texttt{Nomic Embed v2} instead places sparse expert layers inside the encoder \cite{nussbaum2025}.
Within sparse MoE encoders, spherical barycentric aggregation replaces linear mixing of routed expert outputs with a geometry-aware operator \cite{kachuee2026}.
Outside embedding models, \texttt{LoraHub} learns task-level coefficients over frozen \texttt{LoRA} modules \cite{huang2024}, while \texttt{PHATGOOSE} learns post-hoc, input-dependent gates over specialized adapters \cite{muqeeth2024}.

\FloatBarrier
\setcounter{table}{0}
\setcounter{figure}{0}
\section{Implementation details} \label{app:implementation}
The main experts train for $10$ epochs on $100{,}000$ triples per language.
A separate $20{,}000$-triple split per language is reserved for validation.
Training uses batch size $512$ and seed $0$.
The multilingual expert uses the same language-expert architecture and optimization.
Its training split contains $25{,}000$ triples per language, and its separate validation split contains $5{,}000$ per language.
Each $512$ row training batch contains $128$ rows per language.
The \texttt{MTEB}-trained expert trains on $100{,}000$ triples across the eight \csrvtwo retrieval datasets, with a separate $20{,}000$-triple validation split.
The \texttt{MTEB}-trained expert is produced by five checkpoint-linked training stages lasting $10$, $5$, $2$, $1$, and $8$ epochs.
Each stage uses the same architecture and dataset and rebuilds \texttt{Muon}, \texttt{Adam}, the schedules, and local epoch seeding.
Stages 2--5 initialize from the preceding stage's validation-selected checkpoint.
\morse trains for $10$ epochs on $25{,}000$ triples per language, with a separate $5{,}000$-triple validation split per language, batch size $128$, and seed $0$.
Each optimization stage uses linear warmup over the first $10\%$ of its steps, cosine decay to $10\%$ of its peak learning rate, and gradient clipping at norm $1$.
Expert checkpoints are selected by validation \texttt{Recall@10}, while \morse is selected by validation \texttt{nDCG@10} at $k = 32$.

\textit{Experts.}
The regularization coefficients are $\lambda_{\text{contrastive}} = 0.25$ and $\lambda_{\text{distillation}} = 3$, with temperature $\tau = 0.05$ and \texttt{KL} distillation.
\texttt{Muon} uses learning rate $0.03$, momentum $0.95$, and weight decay $0.01$ for matrix parameters.
\texttt{Adam} uses learning rate $0.0012$, $\beta = (0.9, 0.95)$, $\epsilon = 6.25 \times 10^{-10}$, and weight decay $0.01$ for vector parameters.
For the $1024$ dimensional backbones:
\begin{equation*}
	\begin{aligned}
		\mathcal{K} & = \{2, 2^2, \ldots, 2^{10}\}, \\
		(w_2, \ldots, w_{1024}) &\propto (0.02, 0.04, 0.08, 0.4, 0.3, 0.08, 0.04, 0.02, 0.01, 0.01).
	\end{aligned}
\end{equation*}

The main \texttt{qwen4b} English expert uses:
\begin{equation*}
	\begin{aligned}
		\mathcal{K} & = \{2, 2^2, \ldots, 2^{11}, 2560\}, \\
		(w_2, \ldots, w_{2560}) &\propto (0.005, 0.01, 0.02, 0.37, 0.48, 0.07, 0.025, 0.01, 0.005, 0.001, 0.001, 0.003).
	\end{aligned}
\end{equation*}

The \texttt{MTEB}-trained expert instead uses:
\begin{equation*}
	\begin{aligned}
		\mathcal{K} & = \{2, 2^2, \ldots, 2^{11}, 2560\}, \\
		(w_2, \ldots, w_{2560}) &\propto (0.02, 0.03, 0.2, 0.12, 0.15, 0.15, 0.12, 0.09, 0.06, 0.03, 0.015, 0.015).
	\end{aligned}
\end{equation*}

\begin{table}[!htbp]
	\caption{
		Component ablation for the \texttt{bge0.6b} English expert.
		Results report mean \texttt{Recall@10} at each active dimension $k$.
		Primary and extended retrieval refer to the five- and eight-dataset English groups in \Cref{tab:a2}.
		\textcolor{green}{Green} bold marks the best value in each column.
		Every row is trained only on \texttt{mMARCO}.
	}
	\label{tab:c1}
	\centering
	\tablestyle
	\setlength{\tabcolsep}{3pt}
	\begin{tabular}{@{}lllrrrr@{}}
		\toprule
		model & weights & distillation & \multicolumn{2}{c}{primary} & \multicolumn{2}{c}{extended} \\
		\cmidrule(lr){4-5}\cmidrule(lr){6-7}
		 & & & $k = 16$ & $k = 32$ & $k = 16$ & $k = 32$ \\
		\midrule
		\texttt{linear \sae} & \texttt{uniform} & \texttt{none} & 0.6279 & 0.7125 & 0.2910 & 0.3642 \\
		\texttt{linear \sae} & \texttt{uniform} & $\ell_2$ & 0.6493 & \bestscore{0.7348} & 0.3022 & 0.3793 \\
		\texttt{linear \sae} & \texttt{weighted} & $\ell_2$ & 0.6655 & 0.7249 & 0.3257 & 0.3850 \\
		\texttt{deep \sae} & \texttt{weighted} & $\ell_2$ & 0.6789 & 0.7174 & 0.3297 & 0.3889 \\
		\texttt{deep \sae} & \texttt{uniform} & $D_{\text{KL}}$ & 0.6492 & 0.7156 & 0.3112 & 0.3873 \\
		\rowcolor{light_blue}\texttt{deep \sae} & \texttt{weighted} & $D_{\text{KL}}$ & \bestscore{0.6872} & 0.7311 & \bestscore{0.3312} & \bestscore{0.3909} \\
		\bottomrule
	\end{tabular}

\end{table}

\begin{figure}[!htbp]
	\centering
\includegraphics[width = \linewidth]{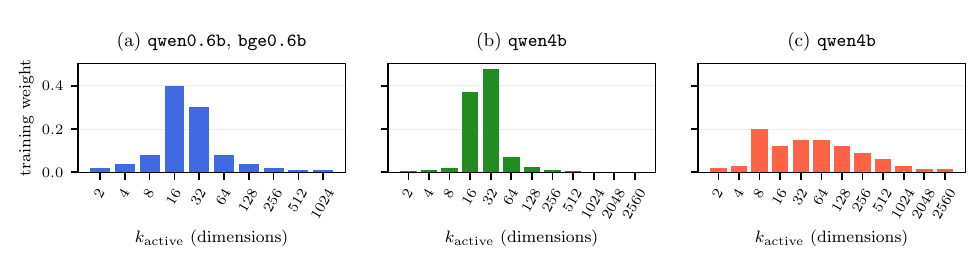}
	\caption{
		Weighted top-$k$ training weights: (a) the main \texttt{qwen0.6b} and \texttt{bge0.6b} experts, (b) the main \texttt{qwen4b} English expert, and (c) the \texttt{MTEB}-trained \texttt{qwen4b} expert.
	}
	\label{fig:expert-kweight-distributions}
\end{figure}

The final \texttt{MTEB}-trained stage weights reconstruction, contrastive retrieval, and distillation by $1.1$, $0.1$, and $10.0$, respectively, with $k_{\text{selection}} = 8$ and $\tau = 0.075$.
The reconstruction weight is $1.0$ in the first four stages.
Its \texttt{Muon} and \texttt{Adam} learning rates are $1.875 \times 10^{-3}$ and $7.5 \times 10^{-5}$, respectively.
Stage 1 uses the initial weight schedule $(0.02, \allowbreak 0.03, \allowbreak 0.07, \allowbreak 0.14, \allowbreak 0.18, \allowbreak 0.18, \allowbreak 0.15, \allowbreak 0.11, \allowbreak 0.06, \allowbreak 0.03, \allowbreak 0.015, \allowbreak 0.015)$.
Stages 2 through 5 use the \texttt{MTEB} weights above.
\begin{table}[!htbp]
	\caption{
		Complete checkpoint-linked training chain for the \texttt{MTEB}-trained expert.
		Stages 2--5 initialize from the preceding stage's validation-selected checkpoint.
		The schedule column refers to the weights over active dimensions defined above.
		The $k_{\text{selection}}$ column gives the checkpoint-selection dimension.
		Loss coefficients are the implemented absolute weights, with reconstruction weighted by $1.0$ in stages 1--4 and $1.1$ in stage 5.
	}
	\label{tab:c2}
	\centering
	\tablestyle
	\setlength{\tabcolsep}{3pt}
	\begin{tabular}{@{}rrlrrrrrr@{}}
		\toprule
		stage & epochs & schedule & $k_{\text{selection}}$ & $\lambda_{\text{contrastive}}$ & $\lambda_{\text{distillation}}$ & $\tau$ & \multicolumn{2}{c}{learning rate} \\
		\cmidrule(lr){8-9}
		 & & & & & & & \texttt{Muon} & \texttt{Adam} \\
		\midrule
		1 & 10 & initial & 16 & 0 & 3.5 & 0.05 & $0.03$ & $0.0012$ \\
		2 & 5 & \texttt{MTEB} & 8 & 0.02 & 10 & 0.05 & $3.75 \times 10^{-3}$ & $1.5 \times 10^{-4}$ \\
		3 & 2 & \texttt{MTEB} & 8 & 0.05 & 3.5 & 0.075 & $1.875 \times 10^{-3}$ & $7.5 \times 10^{-5}$ \\
		4 & 1 & \texttt{MTEB} & 8 & 0.05 & 3.5 & 0.075 & $1.875 \times 10^{-3}$ & $7.5 \times 10^{-5}$ \\
		5 & 8 & \texttt{MTEB} & 8 & 0.1 & 10.0 & 0.075 & $1.875 \times 10^{-3}$ & $7.5 \times 10^{-5}$ \\
		\bottomrule
	\end{tabular}

\end{table}
The stages select local epochs $9$, $5$, $2$, $1$, and $8$, respectively.
The final selected state attains validation \texttt{Recall@10} $0.7414$.

With backbone embeddings cached, the reported $10$ epoch expert training takes $<5$ minutes on a single NVIDIA \texttt{L40S} GPU for both \texttt{bge0.6b} and \texttt{Qwen3-\allowbreak{}Embedding}.
On a saved \texttt{SciFact} probe with $100$ queries and $5183$ documents, the \texttt{bge0.6b} English expert at $k = 16$ takes $1.027\times$ the dense base's total online time, a $2.65\%$ overhead including backbone encoding, the sparse head, and scoring.

\textit{\morse.}\label{par:morse_implementation}
The alignment coefficient is $\lambda_{\text{alignment}} = 0.25$.
\morse uses the main experts' \texttt{Muon} settings.
\texttt{Adam} uses learning rate $0.0006$, $\beta = (0.9, 0.95)$, $\epsilon = 6.25 \times 10^{-10}$, and weight decay $0.01$ for vector parameters.
The encoding map $(W_e, b_e)$ uses a learning-rate multiplier of $0.0333$.
For \texttt{qwen0.6b}, each input expert remains at $k_{\text{input}} = 1024$ throughout training, and the projection dimension is $p = 256$.
Its output objective starts with all weight on $k = 1024$ and, over the first half of training, transitions to uniform weights over $\mathcal{K}_{\morse} = \{2^4, 2^5, \ldots, 2^{10}\}$.

\FloatBarrier
\setcounter{table}{0}
\setcounter{figure}{0}
\section{Interpretability Study} \label{app:interpretability_study}
\subsection{Effect of Sparsity on Structural Geometry} \label{sec:expert-morse-heatmap}
\textit{Setup.}
We study how specialization and expert composition change the geometry of compressed query representations.
The experiment uses 900 English \texttt{BelebeleRetrieval} queries encoded by \texttt{qwen4b}.
Let $z_{\base}(x) \in \real^{2560}$ denote the normalized \base representation and let $T_k(\cdot)$ retain the $k$ coordinates with largest absolute magnitude.
At each budget
\begin{equation*}
	k \in \{2, 2^2, \ldots, 2^{11}, 2560\},
\end{equation*}
we analyze the \base reference and the following three compressed representations:
\begin{align}
	z_{\mrl}^{(k)}(x) & = \operatorname{norm}\left(z_{\base}(x)_{1:k}\right), \\
	z_{\se[en]}^{(k)}(x) & = \operatorname{norm}\left(T_k(e_{\mathrm{en}}(x))\right), \\
	z_{\morse}^{(k)}(x) & = \operatorname{norm}\left(T_k(m(x))\right).
\end{align}
Here $e_{\mathrm{en}}$ is the English specialist and $m$ is the trained \morse mixer over the language experts.
Native \mrl uses the first-$k$ \base coordinates, whereas the expert and \morse select an input-dependent set of active coordinates (support).
The full \base representation is included as the uncompressed reference.
The figure additionally displays \csrvtwo, \csrvtwolinear, and \ma, for seven systems in total.

\begin{figure}[!htbp]
	\centering
	\includegraphics[height = .90\textheight]{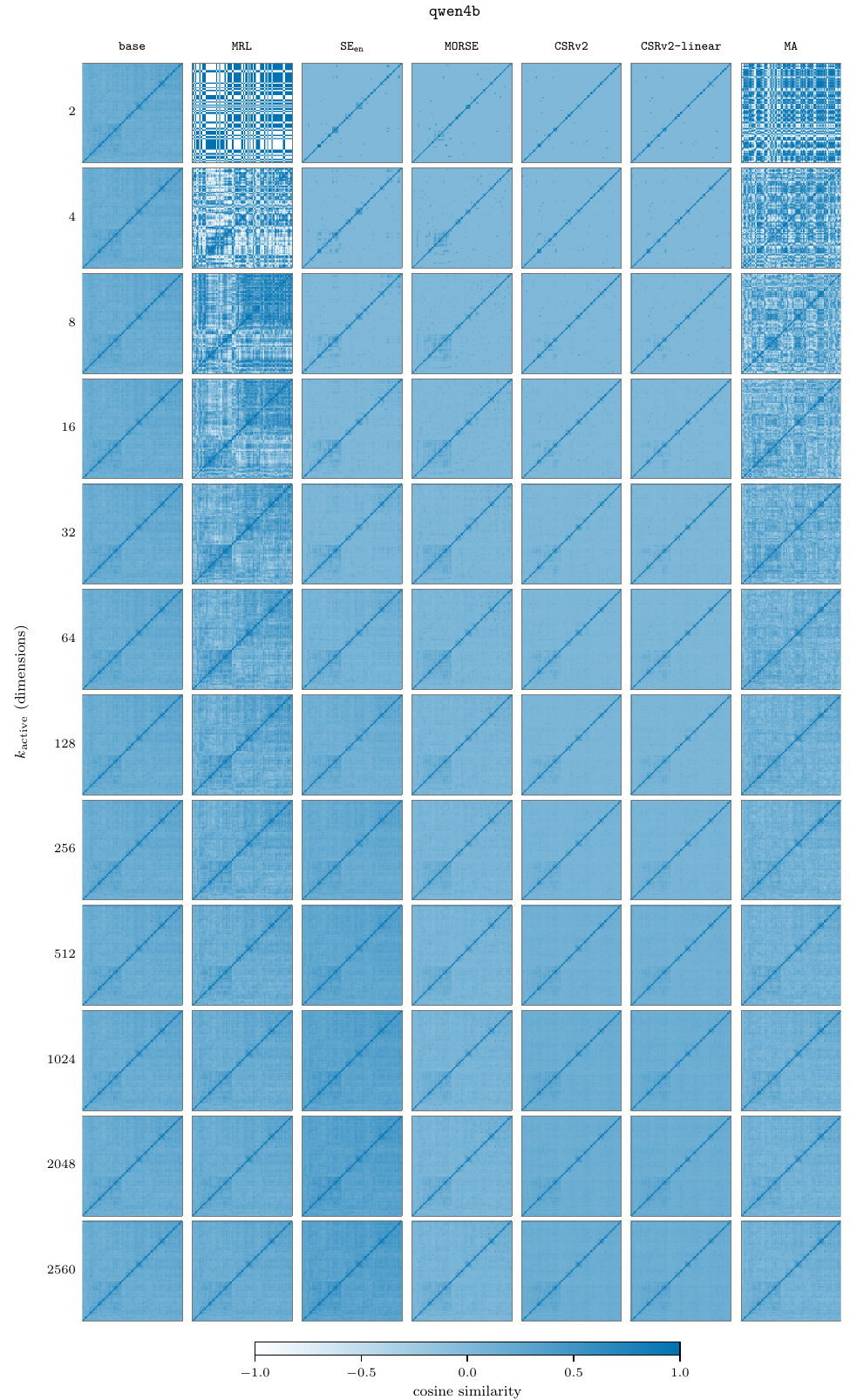}
	\caption{
		\base-ordered cosine-similarity matrices for \texttt{qwen4b}.
		Rows show the 12 widths, and columns compare \base, \mrl, \se[en], \morse, \csrvtwo, \csrvtwolinear, and \ma.
		At small $k$, \mrl exhibits pronounced shared-prefix artifacts, while the expert and \morse retain more of the \base neighborhood structure.
	}
	\label{fig:expert-morse-heatmap}
\end{figure}

For row-normalized representations $Z_s^{(k)} \in \real^{n \times d_s}$, we compare the cosine Gram matrices
\begin{equation*}
	G_s^{(k)} = Z_s^{(k)}Z_s^{(k)\top}.
\end{equation*}
\Cref{fig:expert-morse-heatmap} displays the same 96 queries in every panel.
Their order is fixed by clustering the \base Gram matrix and then reused across systems and widths.
Every panel uses the same cosine range $[-1, 1]$, so color differences are directly comparable.

\textit{Geometry measures.}
Let $H = I - \frac{1}{n}\mathbf{1}\mathbf{1}^{\top}$.
We measure similarity to the base representation using centered kernel alignment (CKA):
\begin{equation*}
	\operatorname{CKA}_s(k) = \frac{\left\langle HG_s^{(k)}H, HG_{\base}H\right\rangle_F}{\norm{HG_s^{(k)}H}_F \norm{HG_{\base}H}_F}.
\end{equation*}
We also report \base-neighbor recall@10, the mean fraction of each query's ten nearest \base neighbors recovered by the compressed representation.
\base has value one for both measures.

\textit{Key findings.}
The low-width difference has a direct geometric explanation.
Like \ma and \herl \cite{kaushik2026}, native \mrl uses one common $k$-coordinate prefix, so under cosine scoring
\begin{equation*}
	\operatorname{rank}\left(G_{\mrl}^{(k)}\right) = \operatorname{rank}\left(Z_{\mrl}^{(k)}\right) \leq k.
\end{equation*}
The English expert and \morse instead use query-dependent supports $S_i$.
Their sample rank is bounded by the union of those supports,
\begin{equation*}
	\operatorname{rank}\left(G_s^{(k)}\right) \leq \min\left(n, \left|\bigcup_i S_i\right|\right),
\end{equation*}
and need not be bounded by the per-query budget $k$.
At $k = 32$, native \mrl has measured numerical rank 30, while both the English expert and \morse have rank 899 on the 900 query sample.
This removes the global shared-subspace bottleneck visible as checkerboard and stripe patterns in the \mrl heatmaps.

The alignment measures show that the additional degrees of freedom preserve \base-relevant relations.
At $k = 32$, the English expert and \morse obtain CKA $0.856$ and $0.826$, compared with $0.640$ for \mrl.
Their \base-neighbor recalls are $0.632$ and $0.605$, compared with $0.382$ for \mrl.
The English expert remains strongest among the compressed systems shown through $k = 512$, with \morse consistently second.
Across $k \leq 512$, \morse remains within $0.040$ CKA and $0.041$ neighbor recall of the English specialist.
Thus, the learned \morse mixture retains most of the specialist's relational geometry while composing multiple language experts.

This advantage is specific to the compressed regime.
At $k = 1024$, native \mrl overtakes \morse in both CKA and neighbor recall.
At $k = 2560$, the \mrl prefix contains every \base coordinate, giving
\begin{equation*}
	G_{\mrl}^{(2560)} = G_{\base}
\end{equation*}
by construction.
The English expert and \morse remain learned transformations, so using all of their output coordinates does not imply equality with \base.
The evidence therefore supports a budget-dependent conclusion:
query-dependent expert supports preserve \base-relative geometry more efficiently at small and moderate active budgets, whereas a sufficiently wide native prefix directly recovers the \base representation.

\subsection{Language-Expert Collision Analysis}
\label{sec:language-collision}

We analyze how trained \morse combines four language experts (English, Japanese, Italian, and Hindi) in a fixed \texttt{qwen0.6b} checkpoint.
The evaluation uses translation-aligned \texttt{Belebele\allowbreak{}Retrieval} subsets containing 900 queries and 488 corpus items per language, with $k \in \{2^3, 2^4, \ldots, 2^{10}\}$ retained coordinates.
Let $c_{e,j}(x)$ denote expert $e$'s signed contribution to retained coordinate $j$ for input $x$.
We define its absolute ownership share and the resulting collision mass as
\begin{equation}
	\begin{aligned}
		p_{e,j}(x) & = \frac{|c_{e,j}(x)|}{\sum_f |c_{f,j}(x)|}, \\
		C_j(x) & = 1 - \sum_e p_{e,j}(x)^2.
	\end{aligned}
	\label{eq:language-collision}
\end{equation}
For four experts, $0 \leq C_j \leq 3/4$; its inverse-Simpson transform $n_{2,j} = 1/(1 - C_j)$ is the effective number of experts contributing to the coordinate.
Thus, low collision means concentrated expert ownership, but does \emph{not} by itself imply lower representation rank, lower intrinsic dimension, or agreement among the signed contributions.

\begin{figure}[!htbp]
	\centering
	\includegraphics[width = .96\linewidth]{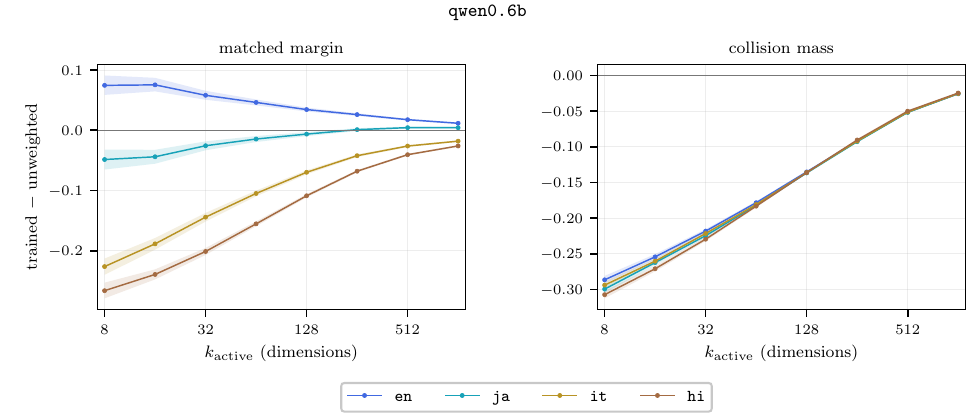}

	\vspace{.4em}
	\includegraphics[width = .98\linewidth]{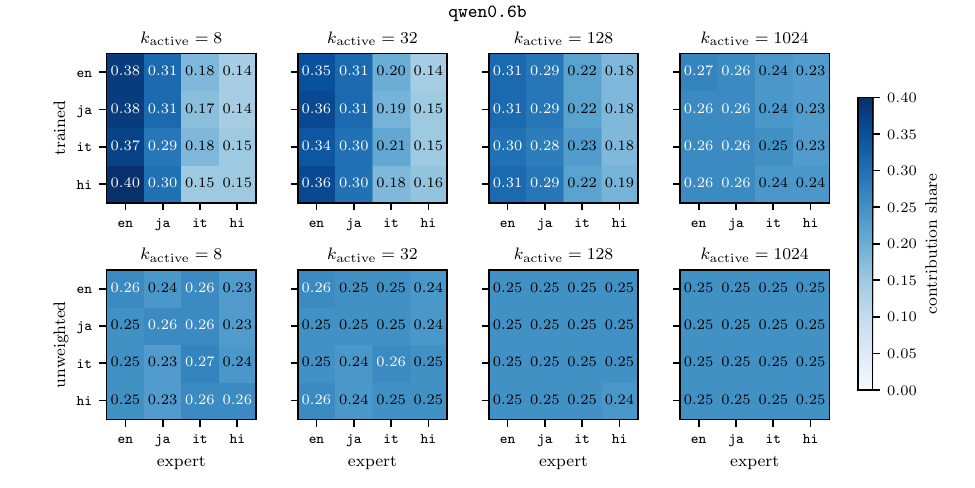}
	\caption{
		Language-expert collision and contribution structure.
		Top: trained-minus-unweighted effects on query representations; negative collision-mass differences indicate more concentrated ownership under trained \morse, with shaded 95\% paired-bootstrap confidence intervals.
		Bottom: mean absolute contribution shares by input language and expert.
		Trained \morse (upper row) learns a stable hierarchy at small and moderate $k$, while equal aggregation (lower row) is nearly uniform; similar rows across languages rule out a hard matching-language switch.
	}
	\label{fig:language-collision-summary}
\end{figure}

Training produces substantially more concentrated ownership than uniform expert aggregation (\Cref{fig:language-collision-summary}, top).
The trained-minus-unweighted collision difference is negative for every one of the 32 language-by-width query comparisons and remains significant after Holm correction; at $k = 32$, the paired differences are $-0.218$, $-0.225$, $-0.222$, and $-0.230$ for English, Japanese, Italian, and Hindi, respectively.
Averaged across languages, trained collision rises from $0.271$ at $k = 8$ to $0.608$ at $k = 1024$, while the corresponding advantage over uniform aggregation narrows from $0.297$ to $0.025$.
The effective expert count consequently grows from $n_2 = 1.43$ to $2.72$: the highest-magnitude coordinates are primarily owned by one expert, whereas lower-magnitude coordinates admitted at larger $k$ are increasingly shared.
Signed cancellation, where expert contributions with opposite signs offset one another, also rises from $0.042$ to $0.621$, so concentrated ownership should not be conflated with expert agreement.

The learned concentration is a shared specialization pattern rather than a hard language router (\Cref{fig:language-collision-summary}, bottom).
At $k = 32$, English inputs allocate mean absolute contribution shares $(0.354, \allowbreak 0.308, \allowbreak 0.195, \allowbreak 0.144)$ to the English, Japanese, Italian, and Hindi experts, respectively.
Japanese, Italian, and Hindi inputs exhibit the same ordering.
Moreover, the matching expert is top-ranked for only $66.2\%$, $32.7\%$, $5.8\%$, and $0.7\%$ of English, Japanese, Italian, and Hindi queries.

\FloatBarrier
\setcounter{table}{0}
\setcounter{figure}{0}
\section{\csrvtwo comparison} \label{app:csrv2}
\begin{figure}[!htbp]
	\centering
\includegraphics[width = \linewidth]{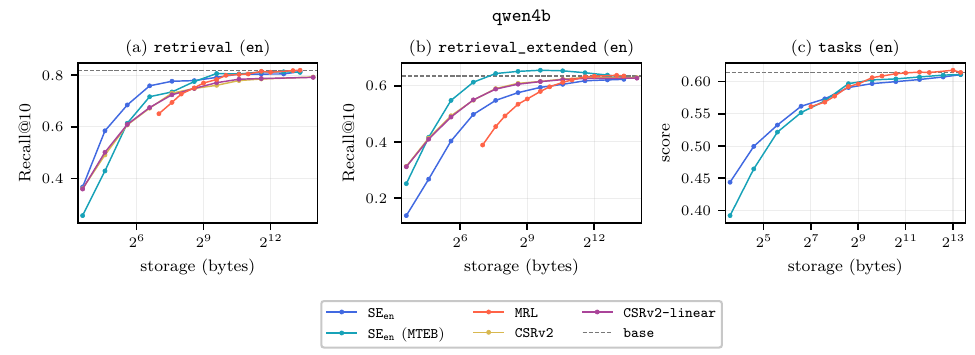}
	\caption{
		\texttt{qwen4b} performance against per-vector storage.
		The panels compare the \texttt{mMARCO} expert, the \texttt{MTEB}-trained diagnostic, and native \mrl on \texttt{retrieval}, \texttt{retrieval\_extended}, and \texttt{tasks}.
		The two retrieval panels also include the released \csrvtwo model and its \texttt{LoRA}-disabled ablation (\csrvtwolinear).
		Retrieval panels report mean \texttt{Recall@10}, while the task panel reports the mean primary metric across the seven non-retrieval tasks.
		\textcolor[HTML]{777777}{Gray} lines mark dense-backbone scores.
	}
	\label{fig:qwen34b-specialization-generalization-metric}
\end{figure}

All \csrvtwo evaluations use the authors' released retrieval artifact, \href{https://huggingface.co/Y-Research-Group/CSRv2-retrieval/tree/af16198ddd83dec2d747756a1fb592378c15c4ac}{\texttt{CSRv2-retrieval} at revision \texttt{af16198}}.
Its sparse representation has $10240$ coordinates, so the plotted $k = 2560$ representations still require sparse coordinate indices.
\Cref{fig:qwen34b-specialization-generalization-metric} contrasts general retrieval supervision with the benchmark-specialized setting of \csrvtwo \cite{guo2026}, which we reproduce in our pipeline with an additional \texttt{MTEB}-trained expert.
At $k = 32$, this diagnostic reaches $0.6433$ mean recall on the eight specialized datasets, compared with $0.5897$ for the released \csrvtwo model and $0.5880$ for its \texttt{LoRA}-disabled ablation.
On the primary English retrieval suite, the \texttt{mMARCO} expert instead reaches $0.7765$ vs. $0.7351$ for the diagnostic, supporting a specialization-transfer trade-off under the compared recipes.
The recipes differ in optimization and total epochs as well as data (\Cref{app:implementation}).

\textit{Benchmark-training limitation.}
Benchmark-specific supervision, as explored by \csrvtwo, can introduce contamination risks when native training data are unavailable.
In our reproduction, five sources use internal partitions of their native test data for training, so their specialized scores measure benchmark fit rather than held-out generalization.
The main \texttt{mMARCO} experts do not train on these benchmarks.

\FloatBarrier
\clearpage
\setcounter{table}{0}
\setcounter{figure}{0}
\section{Detailed results} \label{app:detailed-results}

\begin{figure}[H]
	\centering
	\includegraphics[width = \linewidth]{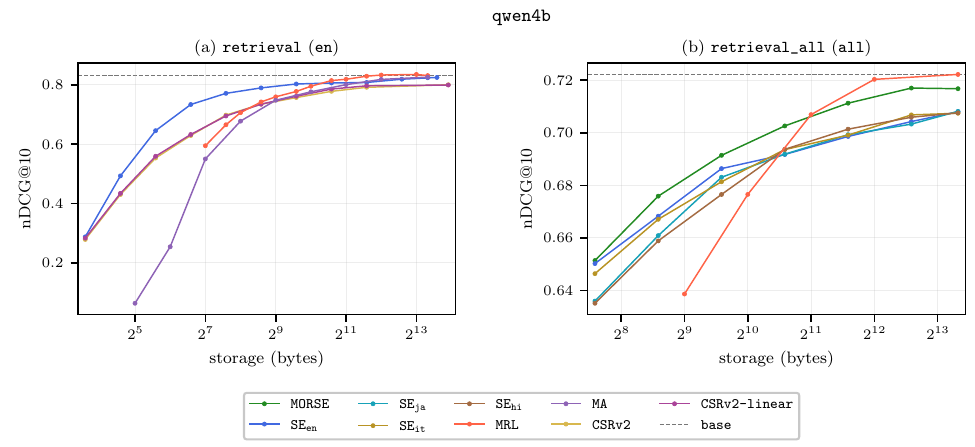}
	\caption{(a) compares \se[en] with compression baselines on English retrieval, while (b) compares \morse and language experts using unweighted cross-lingual averages for \texttt{qwen4b}.
	The x-axis reports storage in bytes.}
	\label{fig:matched_storage_fig_1}
\end{figure}

\begin{table}[H]
	\caption{Per-dataset primary English retrieval for \texttt{qwen4b}.
	Expert and \csrvtwo columns at the same $k$ are storage-matched, as are their $k = 32$ codes and \mrl at $k = 48$.
	Dataset subsets are listed in \Cref{tab:a2}.
	\textcolor{green}{Green} bold marks the best score at each storage budget.}
	\label{tab:retrieval-detail}
	\centering
	\tablestyle
	\begin{tabular}{@{}l>{\columncolor{light_blue}}rr>{\columncolor{light_blue}}rrr@{}}
		\toprule
		dataset & \se[en] & \csrvtwo & \se[en] & \csrvtwo & \mrl \\
		& $k = 16$ & $k = 16$ & $k = 32$ & $k = 32$ & $k = 48$ \\
		\midrule
		\texttt{Recall@10} & & & & & \\
		\texttt{BelebeleRetrieval} & \bestscore{0.9644} & 0.9344 & \bestscore{0.9767} & 0.9622 & 0.9456 \\
		\texttt{MultilingualNanoNQRetrieval} & \bestscore{0.7600} & 0.6600 & \bestscore{0.7900} & 0.7500 & 0.6700 \\
		\texttt{MultilingualNanoHotpotQARetrieval} & \bestscore{0.7900} & 0.5600 & \bestscore{0.8100} & 0.6900 & 0.6800 \\
		\texttt{MultilingualNanoFEVERRetrieval} & \bestscore{0.9667} & 0.9267 & \bestscore{0.9733} & 0.9633 & 0.9067 \\
		\texttt{MultilingualNanoDBPediaRetrieval} & \bestscore{0.3129} & 0.2807 & \bestscore{0.3325} & 0.2857 & 0.2701 \\
		mean & \bestscore{0.7588} & 0.6724 & \bestscore{0.7765} & 0.7302 & 0.6945 \\
		\midrule
		\texttt{nDCG@10} & & & & & \\
		\texttt{BelebeleRetrieval} & \bestscore{0.9127} & 0.8586 & \bestscore{0.9310} & 0.8942 & 0.8805 \\
		\texttt{MultilingualNanoNQRetrieval} & \bestscore{0.5921} & 0.5453 & \bestscore{0.6218} & 0.5924 & 0.5291 \\
		\texttt{MultilingualNanoHotpotQARetrieval} & \bestscore{0.7207} & 0.5065 & \bestscore{0.7764} & 0.6317 & 0.6030 \\
		\texttt{MultilingualNanoFEVERRetrieval} & \bestscore{0.8674} & 0.7447 & \bestscore{0.9084} & 0.8357 & 0.7927 \\
		\texttt{MultilingualNanoDBPediaRetrieval} & \bestscore{0.5738} & 0.4898 & \bestscore{0.6168} & 0.5340 & 0.5201 \\
		mean & \bestscore{0.7333} & 0.6290 & \bestscore{0.7709} & 0.6976 & 0.6651 \\
		\bottomrule
	\end{tabular}

\end{table}
\clearpage

\begin{figure}[p]
	\centering
	\includegraphics[width = \linewidth]{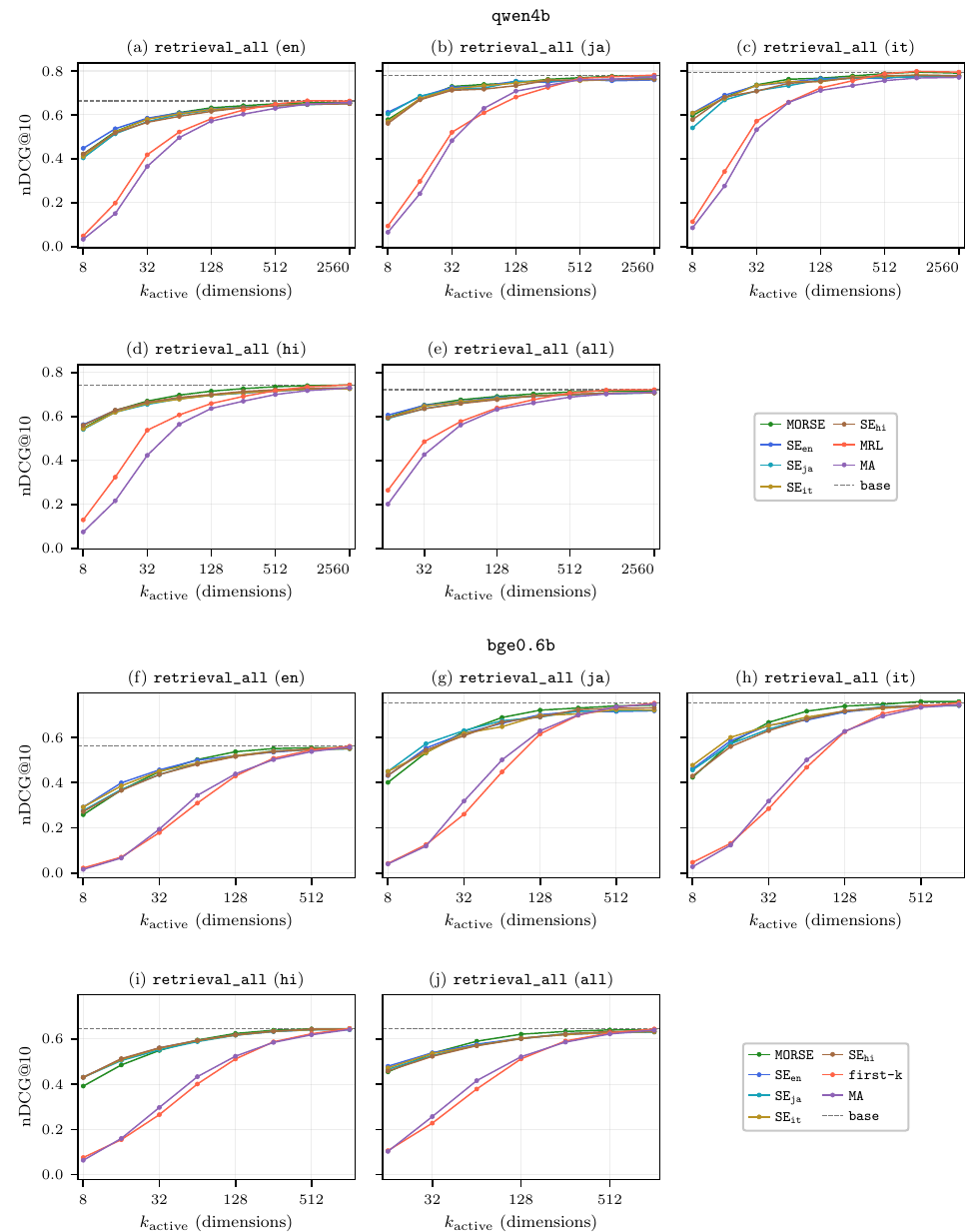}
	\caption{Retrieval performance of \texttt{qwen4b} (top) and \texttt{bge0.6b} (bottom) across four language groups and the 28 dataset \texttt{retrieval\_all} average.
	Each row compares \morse and sparsified experts against compression baselines, with \firstk replacing \mrl for \texttt{bge0.6b}.}
	\label{fig:q4b_bgem3_experts}
\end{figure}

\begin{figure}[p]
	\centering
	\includegraphics[width = \linewidth]{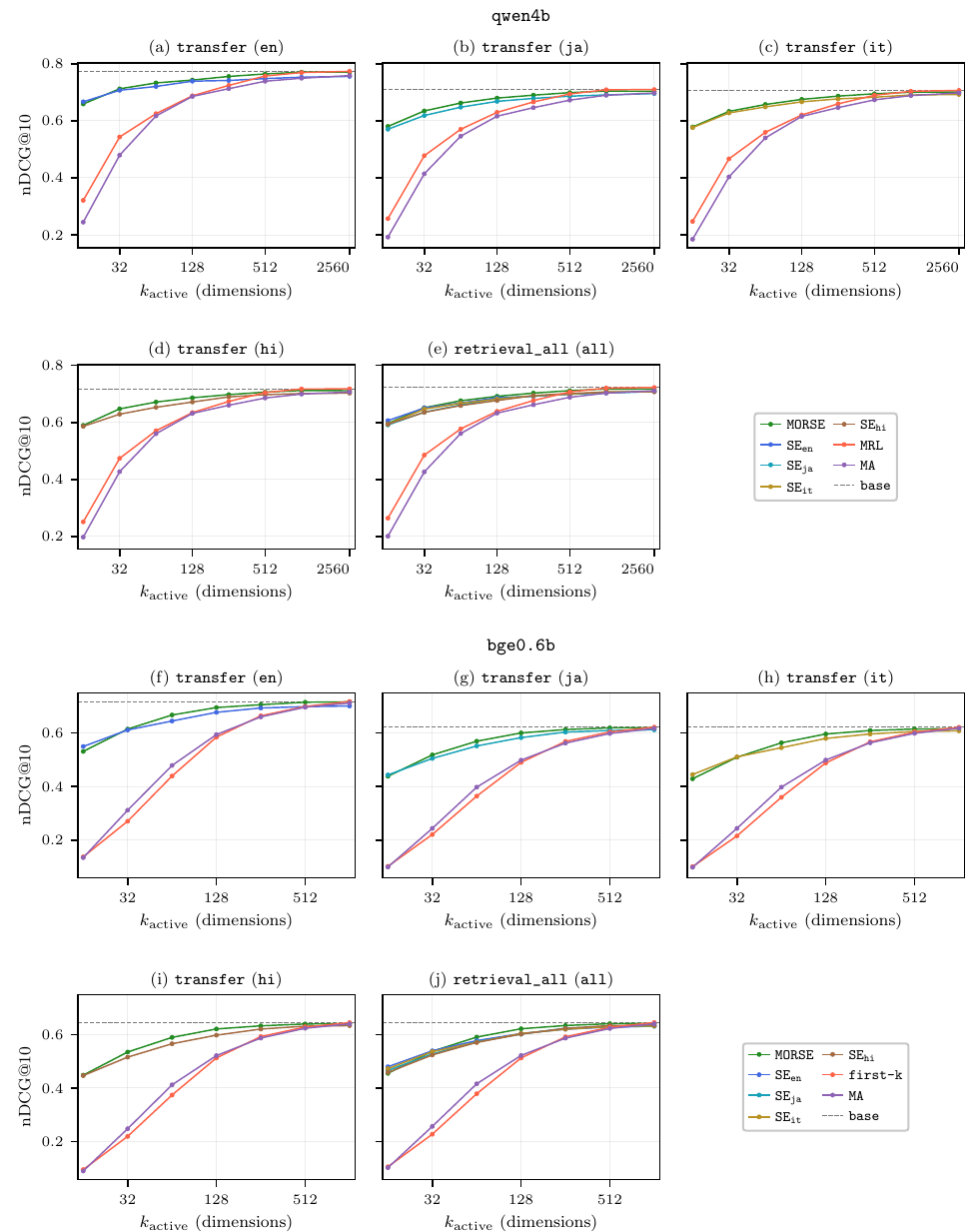}
	\caption{Expert transfer across languages for \texttt{qwen4b} (top) and \texttt{bge0.6b} (bottom) using language-specific experts evaluated outside their training language.
	Panels (e) and (j) report the all-language average; \firstk replaces \mrl for \texttt{bge0.6b}.}
	\label{fig:q4b_bgem3_leave_one_out}
\end{figure}

\begin{table}[p]
	\caption{Non-retrieval task scores for the English \se, \morse, and native baselines at equal vector storage.
	For each active dimension $k$, \texttt{bge0.6b} uses \topk at $k$, while \texttt{Qwen} uses \mrl at $1.5k$.
	Task datasets and subsets are listed in \Cref{tab:a2}.
	The mean summarizes heterogeneous primary metrics, not a full \texttt{MMTEB} score.
	\textcolor{green}{Green} bold marks the highest score within each backbone and active dimension (k).}
	\label{tab:task-detail}
	\centering
	\tablestyle
	\setlength{\tabcolsep}{3pt}
	\begin{tabular}{@{}rl*{8}{r}@{}}
	\toprule
	$k$ & method & bitext & class. & cluster. & pair & rerank. & similarity & summary & mean \\
	& & $F_1$ & accuracy & V-measure & max AP & MAP@10 & Spearman & Spearman & \\
	\midrule
	\multicolumn{10}{@{}l}{\texttt{bge0.6b}} \\
		\rowcolor{light_blue}32 & \se[en] & 0.0769 & 0.4301 & \bestscore{0.5232} & 0.8768 & \bestscore{0.6209} & 0.7557 & \bestscore{0.2917} & 0.5107 \\
		\rowcolor{light_green} & \morse & \bestscore{0.0780} & \bestscore{0.4481} & 0.5194 & 0.8770 & 0.6175 & \bestscore{0.7840} & 0.2789 & \bestscore{0.5147} \\
		 & \topk & 0.0207 & 0.3731 & 0.4935 & \bestscore{0.8796} & 0.4154 & 0.6850 & 0.2531 & 0.4458 \\
	\addlinespace[2pt]
		\rowcolor{light_blue}64 & \se[en] & \bestscore{0.0865} & 0.4481 & 0.5175 & 0.8812 & 0.6404 & \bestscore{0.8307} & 0.3196 & 0.5320 \\
		\rowcolor{light_green} & \morse & 0.0772 & \bestscore{0.4608} & \bestscore{0.5199} & 0.8807 & \bestscore{0.6869} & 0.8088 & 0.3070 & \bestscore{0.5345} \\
		 & \topk & 0.0573 & 0.4096 & 0.5068 & \bestscore{0.8835} & 0.5620 & 0.7768 & \bestscore{0.3279} & 0.5034 \\
	\addlinespace[2pt]
		\rowcolor{light_blue}128 & \se[en] & 0.0929 & 0.4638 & 0.5217 & 0.8788 & 0.6785 & \bestscore{0.8374} & 0.3398 & 0.5447 \\
		\rowcolor{light_green} & \morse & \bestscore{0.1055} & \bestscore{0.4743} & \bestscore{0.5265} & 0.8793 & \bestscore{0.7221} & 0.8371 & \bestscore{0.3451} & \bestscore{0.5557} \\
		 & \topk & 0.0795 & 0.4440 & 0.5051 & \bestscore{0.8870} & 0.6263 & 0.8041 & 0.3216 & 0.5239 \\
	\addlinespace[2pt]
		\rowcolor{light_blue}256 & \se[en] & 0.1082 & 0.4681 & 0.5242 & 0.8800 & 0.6929 & 0.8365 & \bestscore{0.3435} & 0.5505 \\
		\rowcolor{light_green} & \morse & \bestscore{0.1325} & \bestscore{0.4758} & \bestscore{0.5273} & 0.8816 & \bestscore{0.7334} & \bestscore{0.8472} & 0.3408 & \bestscore{0.5626} \\
		 & \topk & 0.1046 & 0.4596 & 0.5227 & \bestscore{0.8845} & 0.6973 & 0.8268 & 0.3399 & 0.5479 \\
	\addlinespace[2pt]
	\midrule
	\multicolumn{10}{@{}l}{\texttt{qwen0.6b}} \\
		\rowcolor{light_blue}32 & \se[en] & 0.0685 & 0.5950 & 0.5410 & 0.8711 & \bestscore{0.8517} & 0.7497 & 0.1986 & 0.5537 \\
		\rowcolor{light_green} & \morse & \bestscore{0.0711} & \bestscore{0.6055} & 0.5626 & 0.8683 & 0.8300 & 0.7943 & 0.2333 & \bestscore{0.5664} \\
		 & \mrl & 0.0547 & 0.5898 & \bestscore{0.5651} & \bestscore{0.8724} & 0.8210 & \bestscore{0.8012} & \bestscore{0.2494} & 0.5648 \\
	\addlinespace[2pt]
		\rowcolor{light_blue}64 & \se[en] & 0.0692 & 0.6052 & 0.5463 & 0.8728 & \bestscore{0.8619} & 0.7956 & 0.2488 & 0.5714 \\
		\rowcolor{light_green} & \morse & \bestscore{0.0788} & \bestscore{0.6227} & 0.5620 & 0.8695 & 0.8597 & 0.8121 & 0.2594 & 0.5806 \\
		 & \mrl & 0.0572 & 0.6149 & \bestscore{0.5730} & \bestscore{0.8748} & 0.8446 & \bestscore{0.8465} & \bestscore{0.2787} & \bestscore{0.5842} \\
	\addlinespace[2pt]
		\rowcolor{light_blue}128 & \se[en] & \bestscore{0.0772} & 0.6140 & 0.5499 & 0.8709 & \bestscore{0.8736} & 0.8219 & 0.2582 & 0.5808 \\
		\rowcolor{light_green} & \morse & 0.0732 & \bestscore{0.6299} & 0.5557 & 0.8703 & 0.8706 & 0.8447 & 0.2760 & 0.5886 \\
		 & \mrl & 0.0703 & 0.6199 & \bestscore{0.5917} & \bestscore{0.8777} & 0.8696 & \bestscore{0.8536} & \bestscore{0.2818} & \bestscore{0.5950} \\
	\addlinespace[2pt]
		\rowcolor{light_blue}256 & \se[en] & \bestscore{0.0946} & 0.6220 & 0.5586 & 0.8718 & \bestscore{0.8899} & 0.8367 & 0.2752 & 0.5927 \\
		\rowcolor{light_green} & \morse & 0.0839 & \bestscore{0.6333} & 0.5697 & 0.8714 & 0.8874 & 0.8558 & \bestscore{0.2825} & \bestscore{0.5977} \\
		 & \mrl & 0.0829 & 0.6212 & \bestscore{0.5759} & \bestscore{0.8806} & 0.8684 & \bestscore{0.8617} & 0.2650 & 0.5937 \\
	\addlinespace[2pt]
	\midrule
	\multicolumn{10}{@{}l}{\texttt{qwen4b}} \\
		\rowcolor{light_blue}32 & \se[en] & 0.0786 & 0.6621 & \bestscore{0.5393} & 0.8581 & 0.8789 & 0.7512 & 0.2441 & 0.5732 \\
		\rowcolor{light_green} & \morse & \bestscore{0.0835} & \bestscore{0.6695} & 0.5156 & 0.8689 & \bestscore{0.8899} & \bestscore{0.7729} & 0.2386 & \bestscore{0.5770} \\
		 & \mrl & 0.0496 & 0.6527 & 0.5284 & \bestscore{0.8825} & 0.8503 & 0.7170 & \bestscore{0.2958} & 0.5681 \\
	\addlinespace[2pt]
		\rowcolor{light_blue}64 & \se[en] & \bestscore{0.1127} & 0.6712 & 0.5348 & 0.8699 & \bestscore{0.8993} & 0.7838 & 0.2636 & 0.5908 \\
		\rowcolor{light_green} & \morse & 0.0930 & \bestscore{0.6754} & 0.5285 & 0.8645 & 0.8896 & \bestscore{0.7930} & 0.2832 & 0.5896 \\
		 & \mrl & 0.0584 & 0.6669 & \bestscore{0.5485} & \bestscore{0.8851} & 0.8797 & 0.7868 & \bestscore{0.3210} & \bestscore{0.5924} \\
	\addlinespace[2pt]
		\rowcolor{light_blue}128 & \se[en] & \bestscore{0.0953} & 0.6736 & 0.5360 & 0.8751 & \bestscore{0.9071} & 0.7954 & 0.2955 & 0.5969 \\
		\rowcolor{light_green} & \morse & 0.0915 & \bestscore{0.6766} & 0.5520 & 0.8694 & 0.9004 & \bestscore{0.8224} & 0.3070 & 0.6027 \\
		 & \mrl & 0.0898 & 0.6746 & \bestscore{0.5680} & \bestscore{0.8824} & 0.9052 & 0.8079 & \bestscore{0.3148} & \bestscore{0.6061} \\
	\addlinespace[2pt]
		\rowcolor{light_blue}256 & \se[en] & 0.0975 & 0.6730 & 0.5389 & 0.8763 & \bestscore{0.9116} & 0.8043 & 0.2976 & 0.5999 \\
		\rowcolor{light_green} & \morse & \bestscore{0.1014} & \bestscore{0.6763} & 0.5641 & 0.8719 & 0.8969 & \bestscore{0.8319} & 0.3101 & 0.6075 \\
		 & \mrl & 0.0970 & 0.6736 & \bestscore{0.5815} & \bestscore{0.8831} & 0.8937 & 0.8267 & \bestscore{0.3294} & \bestscore{0.6121} \\
	\bottomrule
	\end{tabular}
\end{table}

\begin{figure}[p]
	\centering
	\includegraphics[width = \linewidth]{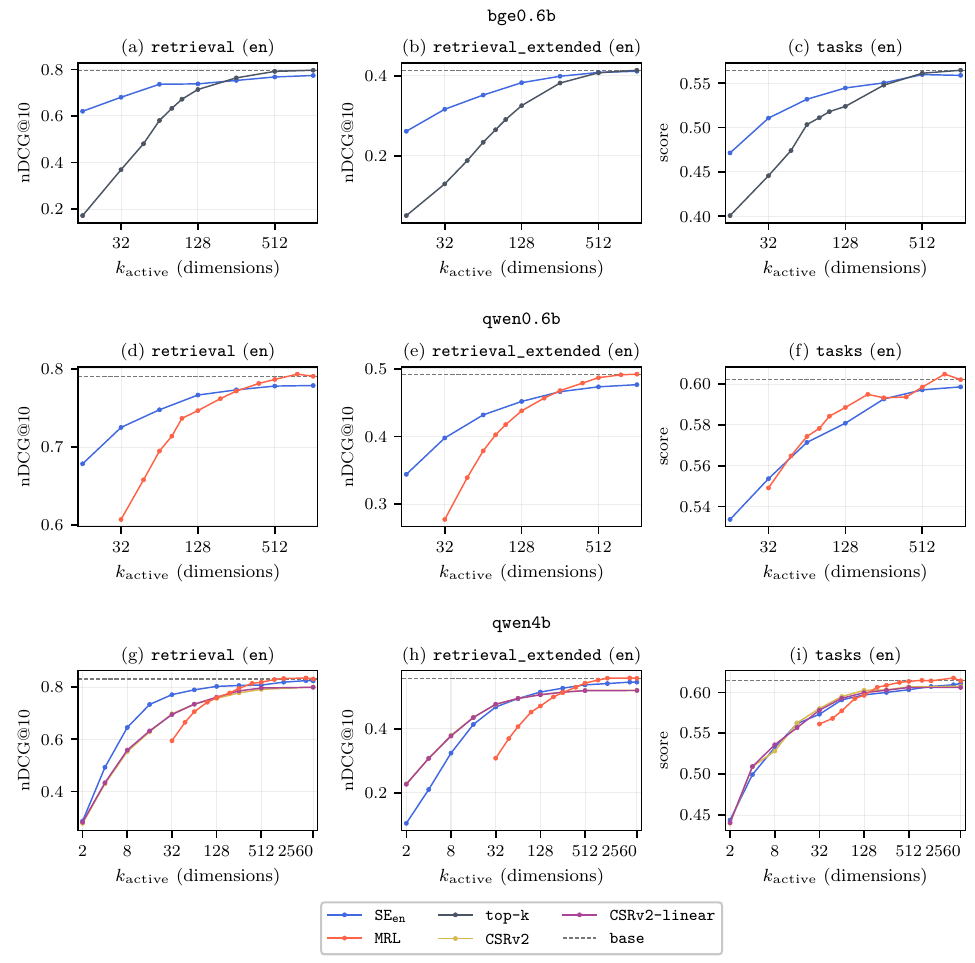}
	\caption{
		Transfer beyond \texttt{mMARCO}: English primary retrieval (5 datasets), extended retrieval (8 datasets), and the 7 non-retrieval tasks in \Cref{tab:task-detail}.
	}
	\label{fig:expert-transfer-metric}
\end{figure}

\begin{table}[p]
	\caption{
		\texttt{MMTEB} retrieval performance for \texttt{qwen0.6b} and retention relative to its full-width \base model.
		Scores average 13 English datasets (five primary and eight extended) and five datasets for each other language.
		Each cell reports the metric score on the first line and \base retention (percent) on the second line.
		\texttt{N} and \texttt{R} denote \texttt{nDCG@10} and \texttt{Recall@10}; \ma denotes the Matryoshka-Adaptor.
		Bold \textcolor{green}{green} marks the best score among non-\base systems; bold black marks \base when it is best overall.
		Bold \textcolor{blue}{blue} marks the highest retention among non-\base systems.
		Ties are highlighted at the displayed two-decimal precision.
		Row tints identify \base (\textcolor{gray}{gray}), the language-matched expert (\textcolor{blue}{blue}), and \morse (\textcolor{green}{green}).}
		\label{tab:qwen3-06b-mmteb-retention}
	\centering
	\tablestyle
	\fontsize{7.25}{9}\selectfont
	\setlength{\tabcolsep}{0.85pt}
\begin{tabular*}{\linewidth}{@{\extracolsep{\fill}}l*{16}{r}@{}}
	\toprule
			method & \multicolumn{2}{c}{$k = 8$} & \multicolumn{2}{c}{$k = 16$} & \multicolumn{2}{c}{$k = 32$} & \multicolumn{2}{c}{$k = 64$} & \multicolumn{2}{c}{$k = 128$} & \multicolumn{2}{c}{$k = 256$} & \multicolumn{2}{c}{$k = 512$} & \multicolumn{2}{c}{$k = 1024$} \\
			 & \texttt{N} & \texttt{R} & \texttt{N} & \texttt{R} & \texttt{N} & \texttt{R} & \texttt{N} & \texttt{R} & \texttt{N} & \texttt{R} & \texttt{N} & \texttt{R} & \texttt{N} & \texttt{R} & \texttt{N} & \texttt{R} \\
			\midrule
	\multicolumn{17}{@{}l}{\texttt{en}} \\
			\rowcolor{light_gray}\base & \scoreretention{\textbf{60.71}}{100.00} & \scoreretention{\textbf{65.59}}{100.00} & \scoreretention{\textbf{60.71}}{100.00} & \scoreretention{\textbf{65.59}}{100.00} & \scoreretention{\textbf{60.71}}{100.00} & \scoreretention{\textbf{65.59}}{100.00} & \scoreretention{\textbf{60.71}}{100.00} & \scoreretention{\textbf{65.59}}{100.00} & \scoreretention{\textbf{60.71}}{100.00} & \scoreretention{\textbf{65.59}}{100.00} & \scoreretention{\textbf{60.71}}{100.00} & \scoreretention{\textbf{65.59}}{100.00} & \scoreretention{\textbf{60.71}}{100.00} & \scoreretention{\textbf{65.59}}{100.00} & \scoreretention{\textbf{60.71}}{100.00} & \scoreretention{\textbf{65.59}}{100.00} \\
			\mrl & \scoreretention{5.67}{9.34} & \scoreretention{8.76}{13.36} & \scoreretention{19.26}{31.72} & \scoreretention{25.54}{38.93} & \scoreretention{40.42}{66.58} & \scoreretention{47.27}{72.07} & \scoreretention{50.03}{82.42} & \scoreretention{56.25}{85.75} & \scoreretention{55.67}{91.70} & \scoreretention{61.10}{93.15} & \scoreretention{58.47}{96.33} & \scoreretention{63.64}{97.03} & \scoreretention{\bestscore{60.23}}{\bestretention{99.21}} & \scoreretention{\bestscore{65.29}}{\bestretention{99.53}} & \scoreretention{\bestscore{60.71}}{\bestretention{100.00}} & \scoreretention{\bestscore{65.59}}{\bestretention{100.00}} \\
\bottomrule
	\end{tabular*}
\end{table}

\begin{table}[p]
	\caption{
		\texttt{MMTEB} retrieval performance for \texttt{qwen4b} and retention relative to its full-width \base model.
		Scores average 13 English datasets (five primary and eight extended) and five datasets for each other language.
		Each cell reports the metric score on the first line and \base retention (percent) on the second line.
		\texttt{N} and \texttt{R} denote \texttt{nDCG@10} and \texttt{Recall@10}; \ma denotes the Matryoshka-Adaptor.
		Bold \textcolor{green}{green} marks the best score among non-\base systems; bold black marks \base when it is best overall.
		Bold \textcolor{blue}{blue} marks the highest retention among non-\base systems.
		Ties are highlighted at the displayed two-decimal precision.
		Row tints identify \base (\textcolor{gray}{gray}), the language-matched expert (\textcolor{blue}{blue}), and \morse (\textcolor{green}{green}).}
		\label{tab:qwen3-4b-morse-0002-mmteb-retention}
	\centering
	\tablestyle
	\fontsize{7.25}{9}\selectfont
	\setlength{\tabcolsep}{0.85pt}
\begin{tabular*}{\linewidth}{@{\extracolsep{\fill}}l*{18}{r}@{}}
	\toprule
			method & \multicolumn{2}{c}{$k = 8$} & \multicolumn{2}{c}{$k = 16$} & \multicolumn{2}{c}{$k = 32$} & \multicolumn{2}{c}{$k = 64$} & \multicolumn{2}{c}{$k = 128$} & \multicolumn{2}{c}{$k = 256$} & \multicolumn{2}{c}{$k = 512$} & \multicolumn{2}{c}{$k = 1024$} & \multicolumn{2}{c}{$k = 2560$} \\
			 & \texttt{N} & \texttt{R} & \texttt{N} & \texttt{R} & \texttt{N} & \texttt{R} & \texttt{N} & \texttt{R} & \texttt{N} & \texttt{R} & \texttt{N} & \texttt{R} & \texttt{N} & \texttt{R} & \texttt{N} & \texttt{R} & \texttt{N} & \texttt{R} \\
			\midrule
	\multicolumn{19}{@{}l}{\texttt{en}} \\
			\rowcolor{light_gray}\base & \scoreretention{\textbf{66.32}}{100.00} & \scoreretention{\textbf{70.56}}{100.00} & \scoreretention{\textbf{66.32}}{100.00} & \scoreretention{\textbf{70.56}}{100.00} & \scoreretention{\textbf{66.32}}{100.00} & \scoreretention{\textbf{70.56}}{100.00} & \scoreretention{\textbf{66.32}}{100.00} & \scoreretention{\textbf{70.56}}{100.00} & \scoreretention{\textbf{66.32}}{100.00} & \scoreretention{\textbf{70.56}}{100.00} & \scoreretention{\textbf{66.32}}{100.00} & \scoreretention{\textbf{70.56}}{100.00} & \scoreretention{\textbf{66.32}}{100.00} & \scoreretention{\textbf{70.56}}{100.00} & \scoreretention{66.32}{100.00} & \scoreretention{\textbf{70.56}}{100.00} & \scoreretention{\textbf{66.32}}{100.00} & \scoreretention{\textbf{70.56}}{100.00} \\
\bottomrule
	\end{tabular*}
\end{table}

\begin{table}[p]
	\caption{
		\texttt{MMTEB} retrieval performance for \texttt{bge0.6b} and retention relative to its full-width \base model.
		Scores average 13 English datasets (five primary and eight extended) and five datasets for each other language.
		Each cell reports the metric score on the first line and \base retention (percent) on the second line.
		\texttt{N} and \texttt{R} denote \texttt{nDCG@10} and \texttt{Recall@10}; \ma denotes the Matryoshka-Adaptor.
		Bold \textcolor{green}{green} marks the best score among non-\base systems; bold black marks \base when it is best overall.
		Bold \textcolor{blue}{blue} marks the highest retention among non-\base systems.
		Ties are highlighted at the displayed two-decimal precision.
		Row tints identify \base (\textcolor{gray}{gray}), the language-matched expert (\textcolor{blue}{blue}), and \morse (\textcolor{green}{green}).}
		\label{tab:bgem3-mmteb-retention}
	\centering
	\tablestyle
	\fontsize{7.25}{9}\selectfont
	\setlength{\tabcolsep}{0.85pt}
\begin{tabular*}{\linewidth}{@{\extracolsep{\fill}}l*{16}{r}@{}}
	\toprule
			method & \multicolumn{2}{c}{$k = 8$} & \multicolumn{2}{c}{$k = 16$} & \multicolumn{2}{c}{$k = 32$} & \multicolumn{2}{c}{$k = 64$} & \multicolumn{2}{c}{$k = 128$} & \multicolumn{2}{c}{$k = 256$} & \multicolumn{2}{c}{$k = 512$} & \multicolumn{2}{c}{$k = 1024$} \\
			 & \texttt{N} & \texttt{R} & \texttt{N} & \texttt{R} & \texttt{N} & \texttt{R} & \texttt{N} & \texttt{R} & \texttt{N} & \texttt{R} & \texttt{N} & \texttt{R} & \texttt{N} & \texttt{R} & \texttt{N} & \texttt{R} \\
			\midrule
	\multicolumn{17}{@{}l}{\texttt{en}} \\
			\rowcolor{light_gray}\base & \scoreretention{\textbf{56.11}}{100.00} & \scoreretention{\textbf{60.94}}{100.00} & \scoreretention{\textbf{56.11}}{100.00} & \scoreretention{\textbf{60.94}}{100.00} & \scoreretention{\textbf{56.11}}{100.00} & \scoreretention{\textbf{60.94}}{100.00} & \scoreretention{\textbf{56.11}}{100.00} & \scoreretention{\textbf{60.94}}{100.00} & \scoreretention{\textbf{56.11}}{100.00} & \scoreretention{\textbf{60.94}}{100.00} & \scoreretention{\textbf{56.11}}{100.00} & \scoreretention{\textbf{60.94}}{100.00} & \scoreretention{\textbf{56.11}}{100.00} & \scoreretention{\textbf{60.94}}{100.00} & \scoreretention{\textbf{56.11}}{100.00} & \scoreretention{\textbf{60.94}}{100.00} \\
			\firstk & \scoreretention{2.23}{3.97} & \scoreretention{3.55}{5.82} & \scoreretention{7.03}{12.53} & \scoreretention{11.14}{18.29} & \scoreretention{17.89}{31.89} & \scoreretention{24.16}{39.64} & \scoreretention{30.96}{55.18} & \scoreretention{37.47}{61.49} & \scoreretention{42.95}{76.54} & \scoreretention{48.36}{79.36} & \scoreretention{50.79}{90.53} & \scoreretention{55.89}{91.72} & \scoreretention{54.43}{97.02} & \scoreretention{59.51}{97.65} & \scoreretention{\bestscore{56.11}}{\bestretention{100.00}} & \scoreretention{\bestscore{60.94}}{\bestretention{100.00}} \\
\bottomrule
	\end{tabular*}
\end{table}

\end{document}